\documentclass[10pt,twocolumn,letterpaper]{article}

\PassOptionsToPackage{table}{xcolor}
\usepackage{cvpr}              %
\usepackage{makecell}
\usepackage[table]{xcolor}
\usepackage{tabularx}
\usepackage{multirow}

\definecolor{cvprblue}{rgb}{0.21,0.49,0.74}
\usepackage[pagebackref,breaklinks,colorlinks,allcolors=cvprblue,hypertexnames=false]{hyperref}

\def\confName{CVPR}
\def\confYear{2027}

\title{\textsc{SpyCraft}: Learning Image Retouching Agents through \\ Asymmetric-Information Self-Play}

\author{
Yujiang Pu$^{1}$\thanks{Work done during an internship at Adobe Research.} \quad Zhixin Shu$^{2}$ \quad Jing Shi$^{2}$ \quad Gang Wu$^{2}$ \\
Qiucheng Wu$^{3}$ \quad Yu Kong$^{1}$ \quad Handong Zhao$^{2}$ \\[3pt]
{\small
$^{1}$Michigan State University \quad
$^{2}$Adobe Research \quad
$^{3}$University of California, Santa Barbara}
}

\begin{document}
\maketitle
\begin{abstract}
Image retouching agents edit photographs through executable operations in professional software, yet improving their policies remains challenging without expert demonstrations or reference edits. Self-play offers a promising way for agents to improve through competition without such supervision, yet simply letting independently generated rollouts compete may leave their shared failure modes unresolved. We introduce \textsc{SpyCraft}, an asymmetric-information self-play framework built around multi-round editing trajectories. Multiple \emph{crafters} independently edit the same image over multiple rounds, while a \emph{spy} observes one crafter's actions and intermediate renders to generate a competing edit from the original image in a single round. A visual \emph{arbiter} evaluates their final edits and provides relative feedback through role-dependent rewards: the spy aims to outperform the crafter it observes, while crafters compete against their peers and the spy. Both roles are jointly optimized within a shared policy, enabling co-evolution through competition. Experiments on two benchmarks demonstrate more faithful execution of fine-grained instructions and fewer insufficient edits compared with the baseline. Further analyses highlight the importance of trajectory-informed competition and show that these gains are achieved without substantially increasing editing rounds.
\end{abstract}    
\section{Introduction}
\label{sec:intro}

Multimodal large language models (MLLMs) have enabled image retouching agents that edit photographs through professional software rather than directly synthesizing pixels~\cite{lin2026jarvisart,wu2026retouchiq,lin2026jarvisevo}.
Given an image and a natural-language instruction, these agents perform multi-round editing by translating the request into executable operations, adjusting parameters in image editing software such as Adobe Lightroom~\cite{adobe_lightroom}, PicsArt~\cite{picsart}, and Claid AI~\cite{claid_ai}.
Such tool-based workflows~\cite{lin2026jarvisevo,yao2026photoagent,zeng2026mira} preserve image resolution while providing precise and interpretable control over visual attributes. Despite these advances, improving the underlying editing policies remains challenging.

\begin{figure}[t]
    \centering
    \includegraphics[width=\linewidth]{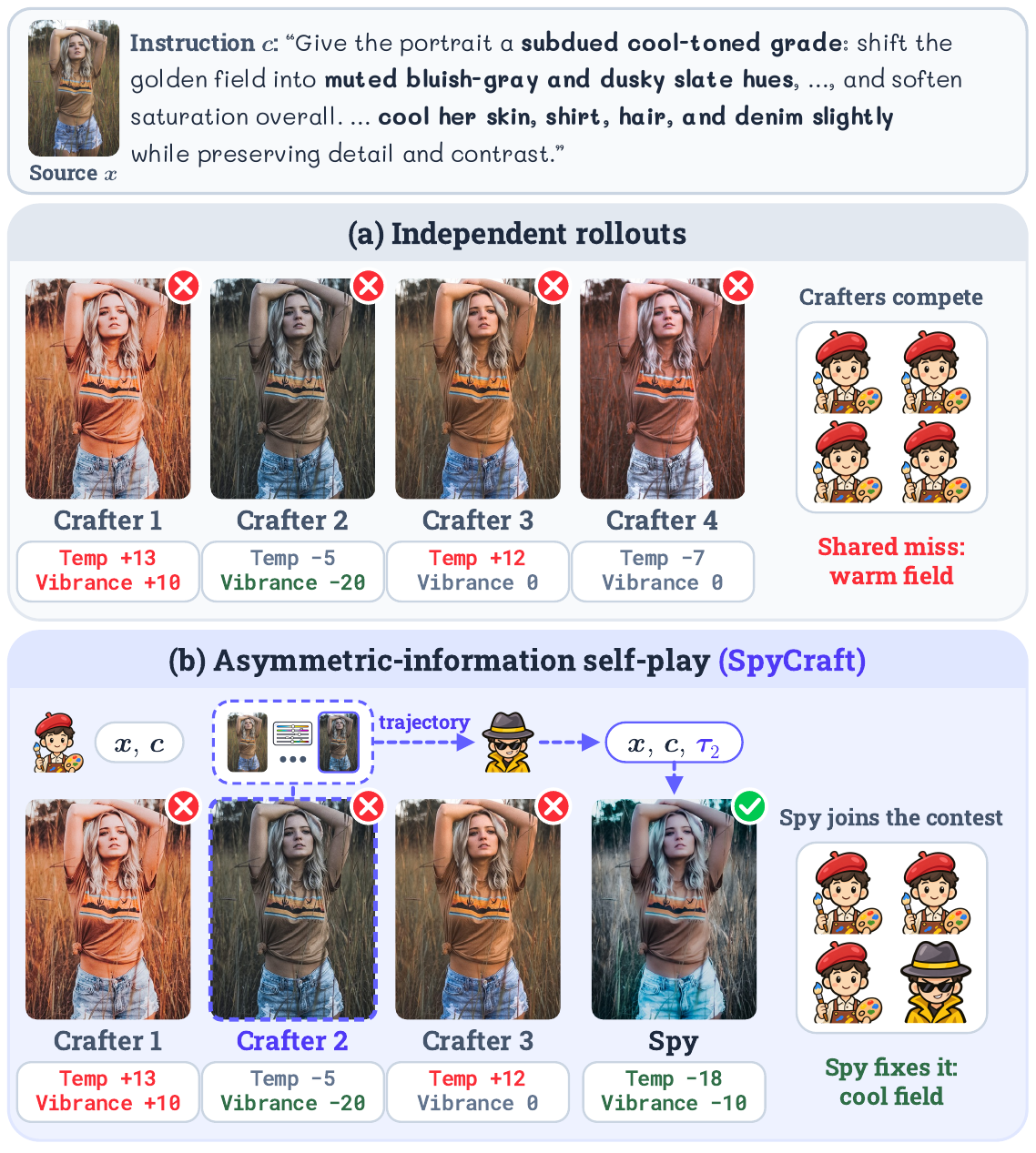}
    \caption{Asymmetric-information competition in image retouching. (a) Independent rollouts exhibit similar failures despite different editing attempts. (b) The spy observes a crafter's editing trajectory and generates a competing edit from the original image in a single round, better following the instruction.}
    \label{fig:headfig}
\end{figure}

One major challenge is the lack of ground-truth supervision. Collecting expert editing trajectories or reference retouched images is expensive, while a single instruction may admit multiple plausible outcomes. Reinforcement learning (RL) offers an alternative by optimizing editing policies based on feedback from their rendered results, without requiring expert demonstrations. 
Existing approaches have explored reward-guided optimization~\cite{lin2026jarvisart} and adaptive evaluation mechanisms that evolve alongside the editing policy. RetouchIQ~\cite{wu2026retouchiq} alternates between optimizing the editing policy and reward model, while JarvisEvo~\cite{lin2026jarvisevo} jointly optimizes editing and evaluation within a unified agent. 
These advances highlight the importance of informative feedback for policy improvement.

Self-play~\cite{tesauro1995temporal,silver2017mastering, silver2018general}  offers a promising direction by allowing agents to learn through competition with opponents generated by their own evolving policies. 
Originally developed in strategic games, self-play has recently been extended to large language models (LLMs)~\cite{wang2026rlvr,zhao2026absolute,liu2026spiral,liu2025chasing}, improving mathematical reasoning, coding, and creative writing capabilities through self-generated challenges and competitive interactions.
While self-play has also been explored in visual reasoning~\cite{wang2026vision, he2025visplay}, it remains underexplored for agents that create visual content through executable tools. 
A straightforward approach is to let independently generated editing rollouts compete based on their final results. However, such competition has its limitations: different rollouts may encounter similar instruction-following failures despite following different trajectories, as illustrated in Fig.~\ref{fig:headfig}(a).
This raises a central question: \emph{how can we construct a more effective self-play game for image retouching agents?}

Multi-round image retouching provides a natural basis for such a game. Each editing attempt produces a trajectory of executable parameter adjustments and their intermediate visual outcomes, revealing how successive operations affect the resulting image. These trajectories offer a source of \emph{information asymmetry} between competing agents. While independent rollouts explore editing solutions separately, an agent observing another editor's trajectory can learn from the adjustments already attempted and their visual effects. This additional information may help the agent avoid repeated failures and explore alternative editing strategies, creating new opportunities for competition beyond comparing independent outcomes.

Building upon this intuition, we introduce \textsc{SpyCraft}, an asymmetric-information self-play training framework for instruction-based image retouching. In each game, multiple \emph{crafters} independently perform multi-round incremental editing following a shared instruction, while a \emph{spy} observes the complete editing trajectory of a selected crafter (the \emph{shadowed crafter}) and generates a competing edit from the original image in a single round. As illustrated in Fig.~\ref{fig:headfig}(b), the spy uses the observed trajectory to produce a cooler-toned edit that better follows the instruction. A visual \emph{arbiter} evaluates their final results and provides relative feedback through role-dependent rewards. The spy aims to outperform its shadowed crafter, while each crafter competes against its peers and the spy. By jointly optimizing both roles within a shared policy, \textsc{SpyCraft} enables crafters and the spy to co-evolve through competition.

We evaluate \textsc{SpyCraft} on two benchmarks: our curated CraftEval and ArtEdit-Bench-Lr~\cite{lin2026jarvisevo}. Without expert trajectories or reference edits as direct supervision, \textsc{SpyCraft} substantially improves standalone editing, with more faithful execution of fine-grained instructions and fewer insufficient edits. Ablation studies support the importance of the trajectory-informed spy and joint crafter-spy optimization. Further analyses show that self-play also improves the spy's trajectory-informed editing, while standalone gains come without substantially more editing rounds.
Our contributions are summarized as follows:
\begin{itemize}
    \item We formulate a task-aligned self-play game for image retouching, leveraging information asymmetry from editing trajectories to construct competitive learning signals.
    \item We introduce \textsc{SpyCraft}, a shared-policy self-play framework that enables crafters and a trajectory-informed spy to co-evolve through role-dependent competition.
    \item We demonstrate consistent improvements on two image retouching benchmarks, with further analyses validating key game design choices and showing gains in both standalone and trajectory-informed editing.
\end{itemize}

\section{Related Work}
\label{sec:related}

\subsection{Image Editing and Retouching Agents}

Image editing has been extensively studied through both traditional enhancement methods and generative models. Early works automate photo enhancement through image-to-image transformations~\cite{isola2017image,chen2018deep,meng2021sdedit} or interpretable editing operations and parameter adjustments~\cite{hu2018exposure,yu2018deepexposure,ke2022harmonizer,kosugi2020unpaired}. Instruction-guided generative approaches~\cite{brooks2023instructpix2pix,zhang2023magicbrush,duan2025diffretouch} further enable image manipulation through pretrained diffusion models.
Recent multimodal agents extend image editing beyond direct generation or parameter prediction by incorporating reasoning, tool execution, and visual feedback. Tool-based methods~\cite{lin2026jarvisart,wu2026retouchiq,lin2026jarvisevo} translate natural-language instructions into executable editing operations in professional software such as Lightroom, while multi-tool agents~\cite{zhu2026canvasagent,shen2026imagagent} coordinate image generation, editing, and manipulation through structured workflows. Beyond tool execution, iterative methods~\cite{lin2026jarvisevo,yao2026photoagent,zeng2026mira} incorporate visual planning, intermediate observations, and reflection to progressively refine editing outcomes.
Together, these works establish a foundation for image editing agents that combine executable actions with iterative visual feedback, enabling more adaptive and controllable editing workflows.

\subsection{Reinforcement Learning and Self-Play}

Reinforcement learning~\cite{ouyang2022training, yang2025r1, shen2025vlm, liu2025visual, huang2026vision} has enabled language and multimodal models to improve beyond supervised imitation through feedback from task outcomes and model interactions. Self-improvement methods construct learning signals without relying on curated problem-answer pairs, as explored in Absolute Zero~\cite{zhao2026absolute} and R-Zero~\cite{huang2026r} through self-generated tasks and evolving problem-solving challenges. Competitive self-play offers another approach, where agents learn through interactions with evolving opponents. SPIRAL~\cite{liu2026spiral} studies self-play in zero-sum language games, while Self-RedTeam~\cite{liu2025chasing} explores shared-policy attacker-defender competition. Information-asymmetric games further introduce differences in what participants observe, as explored in Vision-Zero~\cite{wang2026vision} for visual reasoning and RLSVR~\cite{wang2026rlvr} for open-ended text generation.

For image retouching agents, JarvisArt~\cite{lin2026jarvisart} employs GRPO-based optimization to improve instruction-guided editing. RetouchIQ~\cite{wu2026retouchiq} alternates between optimizing the editing policy and an adaptive reward model, while JarvisEvo~\cite{lin2026jarvisevo} jointly optimizes an editor and evaluator and separately trains reflection capabilities. These methods explore policy improvement through reward-guided learning and policy-evaluator co-evolution. 
In contrast, \textsc{SpyCraft} constructs a trajectory-informed competitive game for image retouching, jointly optimizing the crafter and spy roles within a shared policy.
\section{\textsc{SpyCraft}}
\label{sec:method}

\begin{figure*}[t]
  \centering
   \includegraphics[width=\linewidth]{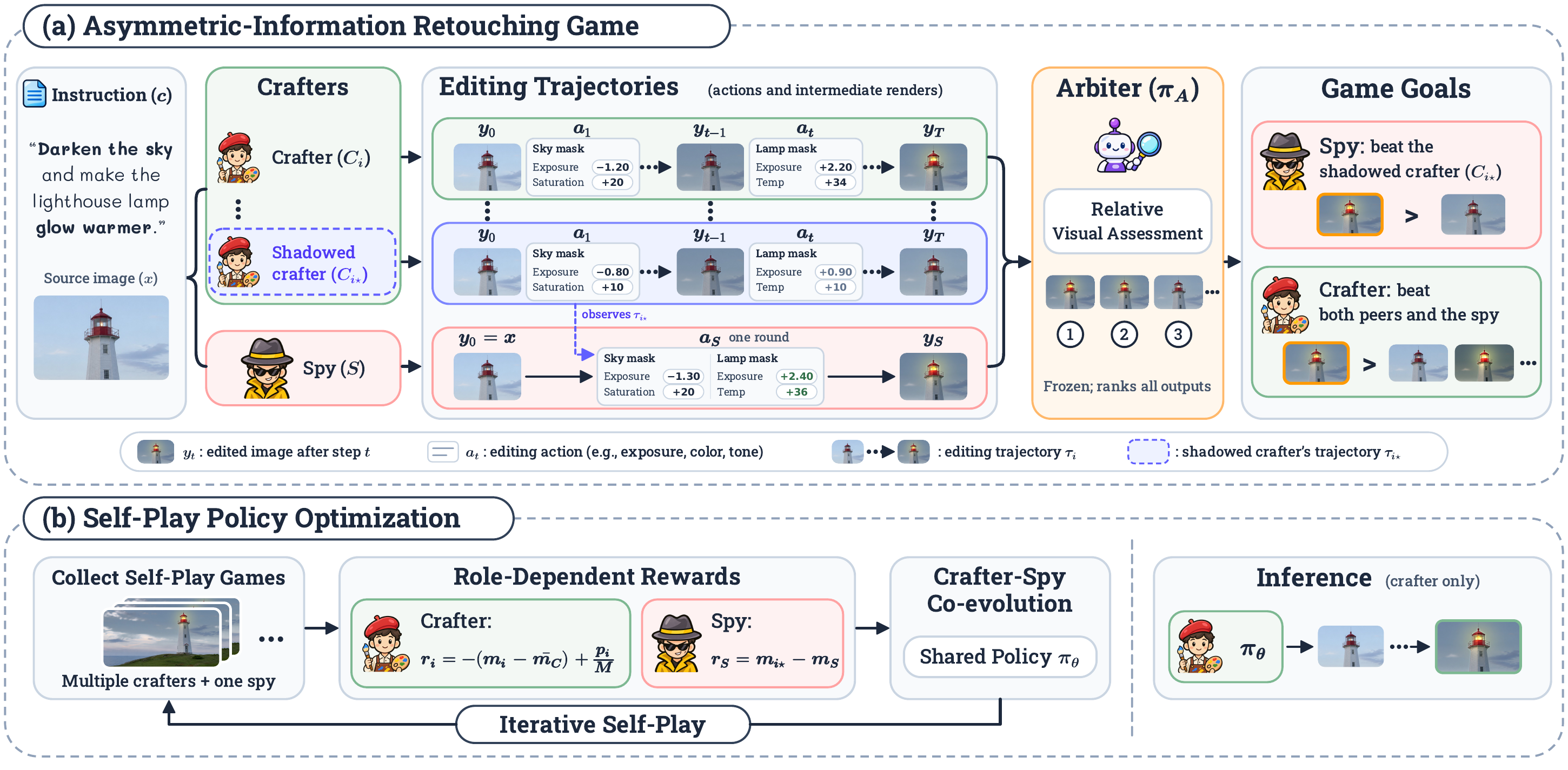}

   \caption{\textbf{Overview of \textsc{SpyCraft}.} (a) Given a source image and an editing instruction, crafters independently retouch the image through iterative editing. One crafter is randomly designated as the shadowed crafter, whose editing trajectory is made available to the spy; conditioned on this trajectory, the spy generates a complete editing parameter set in one round and applies it to the original image to produce a competing edit. A visual arbiter ranks the resulting images, from which role-dependent rewards are computed. (b) The rollouts of both roles update a shared policy through repeated self-play games. Here, $m_i$, $m_S$, and $m_{i^*}$ denote the average ranks of crafter $i$, the spy, and the shadowed crafter, respectively; $\overline{m}_C$ is the average crafter rank, $p_i$ is the fraction of judgments in which crafter $i$ outranks the spy, and $M$ is the number of crafters.}
   \label{fig:framework}
\end{figure*}

In this section, we introduce \textsc{SpyCraft}, an asymmetric-information self-play framework for improving instruction-following image retouching agents without reference edits or expert trajectories. As illustrated in Fig.~\ref{fig:framework}, \textsc{SpyCraft} constructs a competitive game between independent crafters and a spy with privileged access to one crafter's editing trajectory. A frozen visual arbiter evaluates their final edits and provides role-dependent rewards for jointly optimizing both roles within a shared policy. We first formulate the image retouching task in Sec.~\ref{sec:formulation}, then describe the asymmetric crafter-spy game in Sec.~\ref{sec:game} and the self-play policy optimization in Sec.~\ref{sec:optimization}.

\subsection{Problem Formulation}
\label{sec:formulation}

We consider instruction-guided image retouching, where an agent modifies a source image according to a natural-language instruction through interactions with an external editing environment. Let $x$ denote the source image and $c$ the editing instruction. Rather than directly generating pixels, the agent produces executable editing parameters that are applied by an image editing engine. Given a policy $\pi_\theta$, the editing process proceeds iteratively:
\begin{equation}
a_t \sim \pi_\theta(\cdot \mid x,c,h_t), \qquad
y_t = \mathcal{E}(y_{t-1},a_t),
\label{eq:creation}
\end{equation}
where $y_0=x$, $a_t$ denotes the editing parameters at step $t$, $\mathcal{E}$ is the editing environment, and $y_t$ is the resulting image. The interaction history $h_t$ contains previous editing actions, rendered outcomes, and associated interactions, allowing the agent to refine its decisions based on visual feedback. After $T$ editing steps, the agent produces a final edited image $y_T$ and an editing trajectory $\tau=\{(a_t,y_t)\}_{t=1}^{T}$.

Our goal is to improve the policy's ability to faithfully follow editing instructions without requiring reference retouched images or expert editing trajectories. To this end, \textsc{SpyCraft} constructs competitive learning signals from the agent's own editing attempts, enabling policy improvement through self-play.

\subsection{Asymmetric-Information Retouching Game}
\label{sec:game}

An information-asymmetric game involves participants with unequal access to task-relevant information, creating opportunities for competition under different information conditions. In \textsc{SpyCraft}, multiple crafters independently attempt the same editing task, while a spy gains privileged access to one crafter's editing trajectory. The spy uses this editing experience to generate a competing edit from the source image, while crafters compete without access to one another's editing processes. An arbiter then ranks their final edits, providing relative feedback that drives self-play.

\noindent\textbf{Independent Drafting.}
Given a training instance $(x,c)$, \textsc{SpyCraft} constructs a game involving $M$ crafters and one spy, with $N=M+1$ participants. All participants share the same editing policy $\pi_\theta$ but operate under different information conditions. Let $\mathcal{C}=\{1,\ldots,M\}$ denote the set of crafters. Each crafter independently performs the editing task using the complete instruction $c$, producing an editing trajectory $\tau_i$ and a final retouched image $y_i$ following the interaction process defined in Sec.~\ref{sec:formulation}. These independent attempts provide diverse editing outcomes for the same task.
One crafter is randomly designated as the \emph{shadowed crafter}, indexed by $i^\star\in\mathcal{C}$. Its editing trajectory $\tau_{i^\star}$ is made available to the spy. The shadowed crafter remains an independent crafter and participates in the same game.

\noindent\textbf{Trajectory-informed Editing.}
While crafters edit incrementally over multiple rounds, the spy performs a single-round edit of the original image, conditioned on the complete instruction and the shadowed crafter's editing trajectory. The trajectory contains the crafter's editing parameters and intermediate rendered images, providing additional context for the spy to generate its own editing parameters using the shared policy:
\begin{equation}
a_S\sim\pi_\theta(\cdot\mid x,c,\tau_{i^\star}),
\qquad
y_S=\mathcal{E}(x,a_S),
\label{eq:revision}
\end{equation}
where $a_S$ is the spy's editing parameter set, applied to the original image $x$ to produce its competing edit $y_S$.

\noindent\textbf{Relative Visual Assessment.}
After all participants complete their edits, a frozen vision-language model~\cite{qwen3.8} serves as the arbiter $\pi_A$ and compares the resulting images against the instruction $c$. Given the source image $x$, instruction $c$, and the $N$ edited images $\mathcal{Y}=\{y_1,\ldots,y_M,y_S\}$, 
where \(y_i\) denotes crafter \(i\)'s final output and \(y_S\) denotes the spy's final output,
the arbiter ranks them according to their instruction-following fidelity:
\begin{equation}
\sigma_k\sim\pi_A(\cdot\mid x,c,\mathcal{Y}),
\qquad k=1,\ldots,K,
\label{eq:arbiter}
\end{equation}
where $\sigma_k$ ranks the edited images from most to least faithful in the $k$-th independent judgment. Image labels are shuffled across judgments to reduce positional bias. The arbiter does not observe the participants' roles or editing trajectories. These relative assessments are subsequently used to construct competitive rewards for the crafters and spy, as described in Sec.~\ref{sec:optimization}.

\subsection{Self-Play Policy Optimization}
\label{sec:optimization}

\noindent\textbf{Role-Dependent Rewards.}
The arbiter's relative assessments are translated into role-dependent rewards that encourage competition among crafters and between crafters and the spy. Given the $K$ rankings defined in Sec.~\ref{sec:game}, we compute the mean normalized rank of each participant as
\begin{equation}
m_i=\frac{1}{K}\sum_{k=1}^{K}
\frac{\operatorname{rank}_{\sigma_k}(i)-1}{N-1},
\label{eq:mean_rank}
\end{equation}
where $\operatorname{rank}_{\sigma_k}(i)$ denotes participant $i$'s position in the $k$-th ranking, with smaller values indicating better instruction following. Averaging across multiple judgments reduces sensitivity to individual rankings and provides a relative measure of each participant's editing performance.

Subsequently, the spy is rewarded for outperforming the shadowed crafter, while crafters compete both with one another and with the spy:
\begin{equation}
\begin{aligned}
r_S &= m_{i^\star}-m_S,\\
r_i &= -\big(m_i-\overline{m}_C\big)+\frac{1}{M}p_i,
\qquad i\in\mathcal{C},
\end{aligned}
\label{eq:competitive_reward}
\end{equation}
where
\begin{equation}
\begin{aligned}
\overline{m}_C &= \frac{1}{M}\sum_{j\in\mathcal{C}}m_j,\\
p_i &= \frac{1}{K}\sum_{k=1}^{K}
\mathbb{I}\big[
\operatorname{rank}_{\sigma_k}(i)<\operatorname{rank}_{\sigma_k}(S)
\big].
\end{aligned}
\label{eq:reward_terms}
\end{equation}
Here, $\overline{m}_C$ is the average crafter rank, and $p_i$ is the fraction of judgments in which crafter $i$ is ranked above the spy. A positive spy reward indicates that its edit is judged more faithful to the instruction than the shadowed crafter's edit. For crafters, the first reward term encourages outperforming other independent drafts, while the second rewards outperforming the informed spy. Together, these role-dependent rewards create competitive learning signals as both roles co-evolve through self-play. Editing sessions that fail due to invalid actions receive a fixed penalty in place of the competitive reward, encouraging valid tool execution.

\noindent\textbf{Role-conditioned Advantage Estimation.}
Although crafters and the spy share the same policy, they receive rewards from distinct competitive objectives, which may lead to different reward distributions. A shared baseline could therefore introduce systematic offsets in their advantages, while per-game role-wise normalization is impractical with only one spy per game. To address this, we adopt role-conditioned advantage estimation~\cite{liu2026spiral}, maintaining separate reward baselines for the two roles using bias-corrected exponential moving averages (EMAs) across training iterations. For each role, the advantage is computed by subtracting its running baseline, estimated from previous iterations:
\begin{equation}
A_i=r_i-b_C,\quad i\in\mathcal{C},
\qquad
A_S=r_S-\max(b_S,0),
\label{eq:rae}
\end{equation}
where $b_C$ and $b_S$ estimate the expected rewards for crafters and the spy, respectively. Notably, we floor the spy's baseline at zero to prevent spy edits that merely match the shadowed crafter from receiving positive advantages when its historical reward is negative. Details of the EMA updates are provided in the supplementary material.

\noindent\textbf{Crafter-Spy Co-evolution.}
All participants are optimized through the single shared policy $\pi_\theta$, using a PPO-style~\cite{schulman2017proximal} clipped objective with KL regularization:
\begin{equation}
\begin{aligned}
\mathcal{L}(\theta) ={}&
-\mathbb{E}_\ell\Big[\min\big(\rho_\ell A_\ell,\,
\operatorname{clip}(\rho_\ell,1-\epsilon,1+\epsilon)A_\ell\big)\Big]\\
&+\kappa D_{\mathrm{KL}}\big(\pi_\theta\,\Vert\,\pi_{\mathrm{ref}}\big),
\end{aligned}
\label{eq:ppo}
\end{equation}
where $\ell$ indexes generated tokens, $\rho_\ell$ is the probability ratio between the current and rollout policies, $A_\ell$ is the corresponding role-conditioned advantage, and $\pi_{\mathrm{ref}}$ is the initial policy. Crafter and spy trajectories both update the same parameters, rather than separate policies for the two roles. At inference, the trained policy operates as a standalone editing agent, without the spy or arbiter.

\section{Experiments}
\label{sec:experiment}

\subsection{Experimental Setup}

\textbf{Datasets.}
We collect 5,000 real-world retouching examples from an online photo-editing community with user consent, each containing an original image and its retouched version. Following~\cite{lin2026jarvisevo}, we use an MLLM~\cite{openai2026gpt56terra} to generate editing instructions from these image pairs, without access to the original editing parameters or trajectories. Self-play training uses only the source images and generated instructions. We evaluate on two benchmarks: (1) CraftEval, our curated benchmark of 200 samples held out from training, and (2) ArtEdit-Bench-Lr~\cite{lin2026jarvisevo}, comprising 400 retouching tasks.

\begin{figure}[t]
    \centering
    \includegraphics[width=\linewidth]{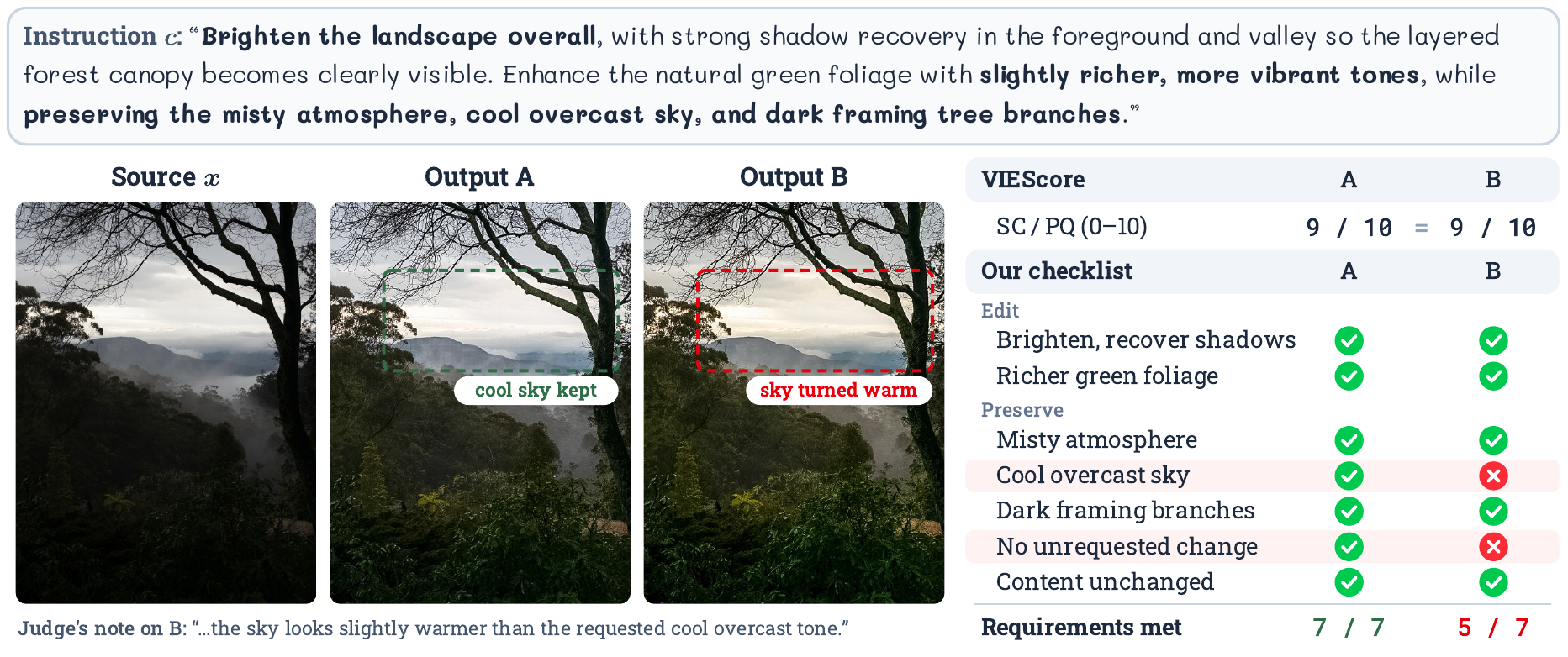}
    \caption{Illustration of holistic \emph{vs.} checklist-based evaluation.}
    \label{fig:metric_example}
\end{figure}

\noindent\textbf{Evaluation Metrics.}
We evaluate instruction following using both holistic and fine-grained metrics. On ArtEdit-Bench-Lr, we follow JarvisEvo~\cite{lin2026jarvisevo} and report VIEScore~\cite{ku2024viescore}, including Semantic Consistency (SC), Perceptual Quality (PQ), and Overall scores. However, holistic scores may obscure specific instruction-following failures, as illustrated in Fig.~\ref{fig:metric_example}, where two outputs receive identical VIEScore ratings despite differing in preservation quality. Inspired by fine-grained evaluation methods~\cite{hu2023tifa,cho2024davidsonian}, we introduce a sample-specific checklist-based protocol for CraftEval. For each sample, GPT-6.1-sol~\cite{openai2026gpt61sol} constructs atomic editing and preservation requirements from the source image, instruction, and expert retouch. Model outputs are then graded against this fixed checklist without access to the expert retouch.
Beyond edit completion and preservation, retouching requires appropriate adjustment strength, as edits may be insufficient or excessive. We therefore report Edit Success Rate (ESR), Preservation Success Rate (PSR), Amount Match Rate (AMR), and Over-Edit Rate (OER), measuring completion, preservation, magnitude agreement, and excessive editing, respectively. Overall is their geometric mean, using $(100-\mathrm{OER})$ in place of OER. We additionally report pixel-level L1 and L2 distances to the expert retouch. More details are provided in the supplementary material.

\noindent\textbf{Implementation Details.}
We initialize \textsc{SpyCraft} from the publicly released JarvisEvo~\cite{lin2026jarvisevo} checkpoint, built on Qwen3-VL-8B, and directly perform self-play reinforcement learning without additional supervised fine-tuning. All roles share a single LoRA adapter~\cite{hu2021lora} with rank 16 and scaling factor $\alpha=16$, applied to the attention and MLP projection layers. Each training game consists of three \emph{crafters} and one \emph{spy}, yielding 32 agent sessions per batch of 8 games. 
We optimize the shared policy using AdamW with a constant learning rate of $3\times10^{-5}$ for 500 steps, with KL regularization against the initial policy. 
We use a frozen Qwen3.8-27B~\cite{qwen3.8} as the visual arbiter to evaluate competing edits during self-play training.
All experiments are conducted on 16 NVIDIA A100 GPUs. 
Further implementation details are provided in the supplementary material.

\begin{table*}[t]
\centering
\renewcommand{\arraystretch}{1.1}
\begin{tabular*}{\textwidth}{@{\extracolsep{\fill}}clccccccc@{}}
\toprule
Category & Method &
$L1_{\times 10^{2}} \downarrow$ &
$L2_{\times 10^{3}} \downarrow$ &
ESR $\uparrow$ & PSR $\uparrow$ &
AMR $\uparrow$ & OER $\downarrow$ &
Overall $\uparrow$ \\
\midrule

\multirow{2}{*}{\textcolor{gray!60}{\shortstack[c]{Proprietary\\API}}}
& \textcolor{gray!60}{GPT-Image-2.5}~\cite{openai2026introducingimages25}
& \textcolor{gray!60}{10.44}
& \textcolor{gray!60}{21.76}
& \textcolor{gray!60}{85.98}
& \textcolor{gray!60}{88.28}
& \textcolor{gray!60}{86.86}
& \textcolor{gray!60}{6.38}
& \textcolor{gray!60}{88.64} \\
& \textcolor{gray!60}{Nano Banana Pro}~\cite{google2025nanobananapro_card}
& \textcolor{gray!60}{8.77}
& \textcolor{gray!60}{15.87}
& \textcolor{gray!60}{86.36}
& \textcolor{gray!60}{93.64}
& \textcolor{gray!60}{88.49}
& \textcolor{gray!60}{2.63}
& \textcolor{gray!60}{91.36} \\

\midrule
\multirow{3}{*}{Diffusion}
& InstructPix2Pix~\cite{brooks2023instructpix2pix}
& 13.96 & 38.32 & 50.69 & 56.11 & 54.32 & 8.14 & 61.38 \\
& FLUX.2-dev~\cite{flux-2-2025}
& 15.55 & 45.11 & 66.33 & 76.93 & 60.58 & 24.53 & 69.50 \\
& Step1X-Edit v1.2~\cite{liu2025step1x}
& 11.29 & 24.74 & \underline{69.21} & 79.05 & \underline{70.96}
& 10.14 & \underline{76.86} \\

\midrule
\multirow{4}{*}{\shortstack[c]{Tool-based\\Agent}}
& MonetGPT~\cite{dutt2025monetgpt}
& 12.86 & 31.83 & 32.04 & \underline{89.78}
& 32.54 & \textbf{1.13} & 55.16 \\
& JarvisArt~\cite{lin2026jarvisart}
& 11.10 & 27.50 & 61.70 & 85.29 & 64.33 & 6.51 & 75.01 \\
& JarvisEvo~\cite{lin2026jarvisevo}
& \underline{10.31} & \underline{21.81} & 63.45 & 85.79 & 64.71 & 4.26 & 76.20 \\
& \textbf{\textsc{SpyCraft} (Ours)}
& \textbf{9.62} & \textbf{18.93}
& \textbf{72.84} & \textbf{90.02}
& \textbf{74.72} & \underline{2.63} & \textbf{83.11} \\

\bottomrule
\end{tabular*}
\caption{Quantitative comparisons on CraftEval.
ESR: success rate of requested atomic edits;
PSR: preservation success rate;
AMR: rate of edits matching the reference magnitude;
OER: rate of edits exceeding the reference magnitude.
Overall is the geometric mean of ESR, PSR, AMR,
and $(100-\mathrm{OER})$ (all in \%).
Among non-proprietary methods, the best and second-best
results are highlighted in \textbf{bold} and
\underline{underlined}, respectively.}
\label{tab:retouch_main1}
\end{table*}

\begin{table}[t]
\centering
\renewcommand{\arraystretch}{1.1} %
\resizebox{\columnwidth}{!}{ %
\begin{tabular}{lccccc}
\toprule
Method & $L1_{\times 10^{2}}\downarrow$ & $L2_{\times 10^{3}}\downarrow$ & SC $\uparrow$ & PQ $\uparrow$ & O $\uparrow$ \\ 
\midrule
GPT-Image-1 & 21.20 & 82.77 & 8.45 & 8.02 & 8.21 \\ 
Nano-Banana & 11.54 & 28.34 & 8.33 & 8.92 & 8.59 \\ 
\midrule
Instruct-Pix2Pix~\cite{brooks2023instructpix2pix}  & 14.22 & 41.18 & 6.93 & 7.37 & 7.00 \\ 
MagicBrush~\cite{zhang2023magicbrush}  & 17.11 & 59.68 & 4.96 & 4.23 & 4.29 \\ 
OmniGen~\cite{xiao2025omnigen}  & 25.53 & 109.55 & 4.57 & 2.60 & 3.20 \\ 
Step1X-Edit~\cite{liu2025step1x}  & 11.78 & 29.96 & 4.36 & 5.80 & 4.83 \\ 
Bagel~\cite{deng2025emerging}  & 16.32 & 51.94 & 8.07 & 7.57 & 7.77 \\ 
UniWorld-v1~\cite{lin2025uniworld}  & 11.79 & 29.40 & 8.34 & 8.69 & 8.49 \\ 
FLUX-1-Kontext~\cite{labs2025flux} & 19.79 & 78.42 & 8.27 & 8.27 & 8.23 \\ 
\midrule
MonetGPT~\cite{dutt2025monetgpt}  & 9.46 & \textbf{17.21} & 6.73 & 8.98 & 7.62 \\ 
JarvisArt~\cite{lin2026jarvisart} & 13.21 & 38.45 & 7.81 & 8.26 & 7.89 \\ 
$\text{JarvisEvo}^\dagger$~\cite{lin2026jarvisevo} & \underline{9.13} & 18.40 & \underline{8.38} & \underline{9.24} & \underline{8.75} \\ 
\textbf{\textsc{SpyCraft} (Ours)} & \textbf{8.93} & \underline{17.81} & \textbf{8.61} & \textbf{9.28} & \textbf{8.92} \\ 
\bottomrule
\end{tabular}
}
\caption{Quantitative comparisons on ArtEdit-Bench-Lr (English Set). Following JarvisEvo~\cite{lin2026jarvisevo}, we adopt its evaluation protocol (using GPT-4o~\cite{openai2024gpt4o} as the judge) and report its published results for baseline methods. $\dag$ indicates our reproduction results.}
\label{tab:artbench}
\end{table}

\begin{table*}[t]
\centering
\renewcommand{\arraystretch}{1.1}
\begin{tabular*}{\textwidth}{@{\extracolsep{\fill}}lcccccccc@{}}
\toprule
Method &
Avg. rounds &
$L1_{\times 10^{2}} \downarrow$ &
$L2_{\times 10^{3}} \downarrow$ &
ESR $\uparrow$ & PSR $\uparrow$ &
AMR $\uparrow$ & OER $\downarrow$ &
Overall $\uparrow$ \\
\midrule
JarvisEvo &
1.47 & 10.31 & 21.81 & 63.45 & 85.79 & 64.71 & 4.26 & 76.20 \\
symmetric GRPO (w/o spy) &
1.62 & 9.75 & 20.01 & \underline{70.59} & 87.41 &
\underline{72.84} & 4.63 & \underline{80.91} \\

\midrule
\addlinespace[2pt]
\textsc{SpyCraft} w/ frozen spy &
1.63 & 9.93 & 21.78 & 69.59 & \underline{89.15} &
70.46 & 4.26 & 80.43 \\
\textsc{SpyCraft} w/ blind spy &
1.61 & \textbf{9.60} & \textbf{18.42} &
67.08 & 87.91 & 70.09 & \underline{3.88} & 79.39 \\
\addlinespace[2pt]
\textsc{SpyCraft} w/o crafter bonus &
1.56 & 10.49 & 23.07 & 68.59 & 87.78 &
70.96 & 4.51 & 79.92 \\

\midrule
\textbf{\textsc{SpyCraft} (Ours)} &
1.51 & \underline{9.62} & \underline{18.93} &
\textbf{72.84} & \textbf{90.02} &
\textbf{74.72} & \textbf{2.63} & \textbf{83.11} \\
\bottomrule
\end{tabular*}
\caption{Ablation studies on CraftEval.
Symmetric GRPO trains four crafters with group-relative rewards.
`Frozen spy' keeps the spy fixed and trains only the crafters.
‘Blind spy’ receives no trajectory and performs independent multi-round editing.
`W/o crafter bonus' drops the $p_i/M$ term from the crafter reward. `Avg. rounds' denotes the average number of editing rounds.}
\label{tab:ablation}
\end{table*}

\subsection{Quantitative Comparison}

We first compare \textsc{SpyCraft} with state-of-the-art image editing methods on CraftEval in Tab.~\ref{tab:retouch_main1}. \textsc{SpyCraft} achieves the highest Overall score among non-proprietary methods, outperforming its base policy JarvisEvo~\cite{lin2026jarvisevo} by 6.91 points. It improves edit completion and adjustment strength by 9.39 and 10.01, respectively, while increasing preservation by 4.23 and reducing over-editing by 1.63. Existing tool-based agents often preserve image content well but fail to fully execute requested edits. For instance, MonetGPT~\cite{dutt2025monetgpt} achieves the lowest OER but also the lowest ESR, reflecting overly conservative editing. In contrast, \textsc{SpyCraft} better balances edit completion, adjustment strength, and preservation. While proprietary frontier models remain stronger in edit completion and magnitude agreement, \textsc{SpyCraft} leads all evaluated non-proprietary methods in Overall score.

We further evaluate \textsc{SpyCraft} on ArtEdit-Bench-Lr~\cite{lin2026jarvisevo} to explore how it performs under a different benchmark dataset and evaluation protocol. As shown in Tab.~\ref{tab:artbench}, \textsc{SpyCraft} outperforms the reproduced JarvisEvo baseline across all five metrics, improving Overall from 8.75 to 8.92, while also reducing pixel-level errors. These gains indicate improved alignment with editing instructions while maintaining high perceptual quality. Moreover, \textsc{SpyCraft} achieves the highest Overall score among all compared methods, including proprietary editing models. These results demonstrate that \textsc{SpyCraft}'s improvements extend beyond CraftEval and its fine-grained evaluation rubric to an established image retouching benchmark.

\subsection{Ablation Study}

\textbf{Asymmetric game \emph{vs.} symmetric GRPO. }
We first investigate whether the asymmetric crafter-spy game provides benefits over symmetric group-relative training. To this end, we remove the spy role and train four independent crafters using the same visual arbiter and training budget. As shown in Tab.~\ref{tab:ablation}, \textsc{SpyCraft} outperforms this GRPO~\cite{shao2024deepseekmath} baseline across all seven metrics, improving Overall by 2.20, ESR by 2.25, and PSR by 2.61. These gains indicate that trajectory-informed competition improves not only edit completion but also preservation and adjustment magnitude, suggesting more effective learning signals than symmetric competition among independent editors.

\noindent\textbf{Is information asymmetry necessary?}
We examine the role of editing trajectories through a blind-spy variant, where the spy receives no trajectory and instead performs independent multi-round editing while retaining its original reward. As shown in Tab.~\ref{tab:ablation}, this variant reduces Overall from 83.11 to 79.39, with decreases of 5.76 and 4.63 in ESR and AMR, respectively. Notably, it also underperforms symmetric GRPO in Overall, despite retaining the spy's competitive objective. These results suggest that trajectory-informed competition provides benefits beyond asymmetric rewards alone, allowing the spy to leverage previously attempted adjustments and their visual effects.

\noindent\textbf{Co-evolution and competitive rewards.}
We next investigate how joint training and role-dependent rewards affect the crafter-spy game. In the frozen-spy variant, the spy retains the initial policy while only the crafters are trained, reducing Overall by 2.68 compared with \textsc{SpyCraft}. This suggests that co-evolving both roles provides more effective competition than training against a fixed opponent. We further remove the crafter's reward for outperforming the spy while retaining trajectory-informed editing. This reduces Overall by 3.19, with ESR and AMR dropping by 4.25 and 3.76, respectively. The resulting model also underperforms symmetric GRPO, indicating that privileged trajectory access alone is insufficient without competitive incentives. Together, these results show the importance of co-evolving roles and competitive rewards in self-play.

\begin{figure}[t]
    \centering
    \includegraphics[width=\linewidth]{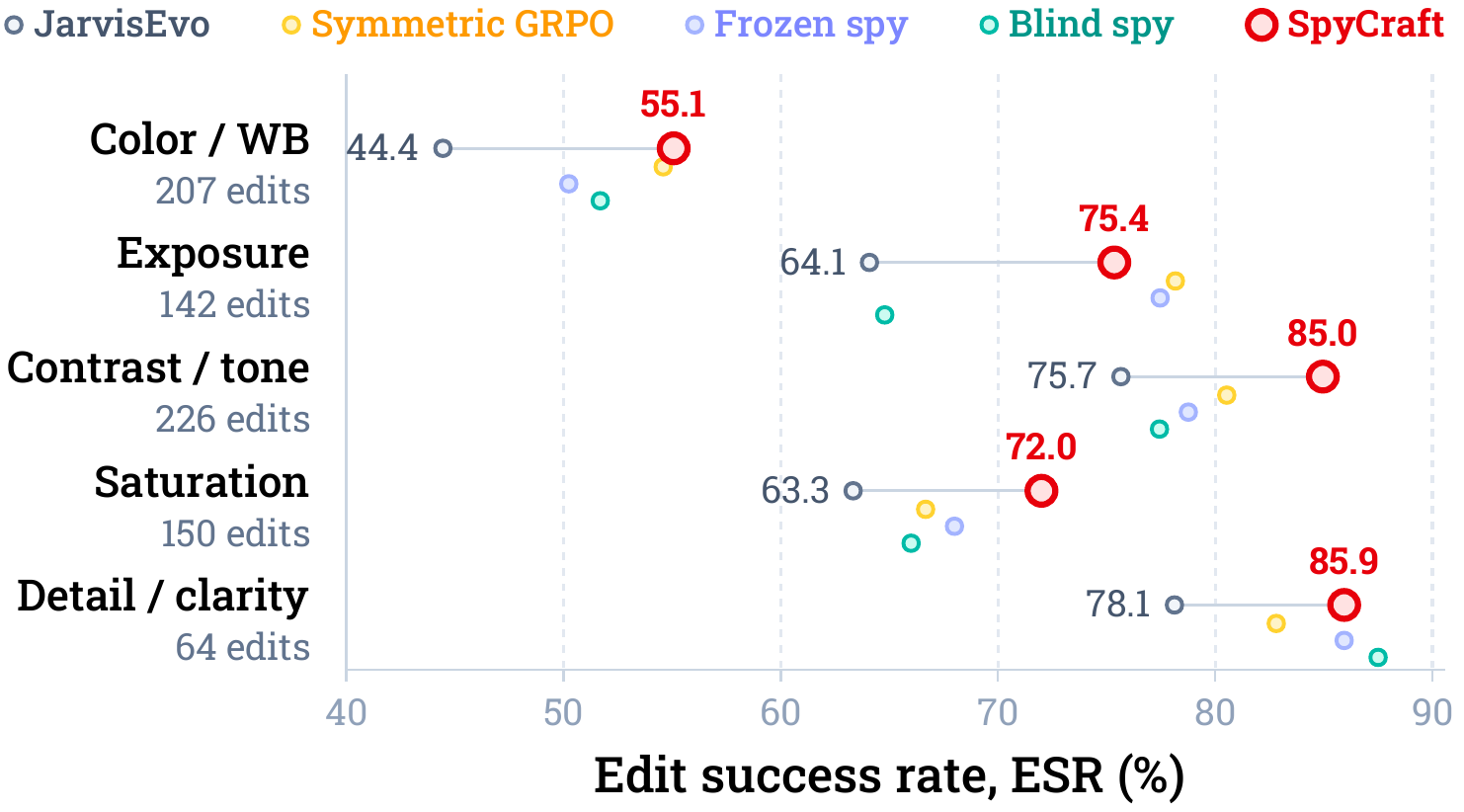}
    \caption{Edit success rate (ESR) by edit type on CraftEval. Each checklist edit requirement is assigned to one type by GPT-6.1-sol.}
    \label{fig:esr}
\end{figure}

\noindent\textbf{What does the crafter improve?}
We further break down edit success by requirement type in Fig.~\ref{fig:esr}. Compared with JarvisEvo, \textsc{SpyCraft} improves success rates across all five categories, with gains ranging from 7.8 to 11.3. \textsc{SpyCraft} shows the largest gains in contrast/tone and saturation adjustments among all compared variants. However, GRPO and the frozen-spy achieve slightly higher success rates on exposure edits, while the blind-spy variant performs best on detail/clarity. Notably, \textsc{SpyCraft} achieves these improvements with 1.51 editing rounds on average, close to the initial policy and fewer than all RL variants. These findings suggest that self-play improves instruction following without substantially increasing editing rounds.

\begin{figure}[t]
    \centering
    \includegraphics[width=\linewidth]{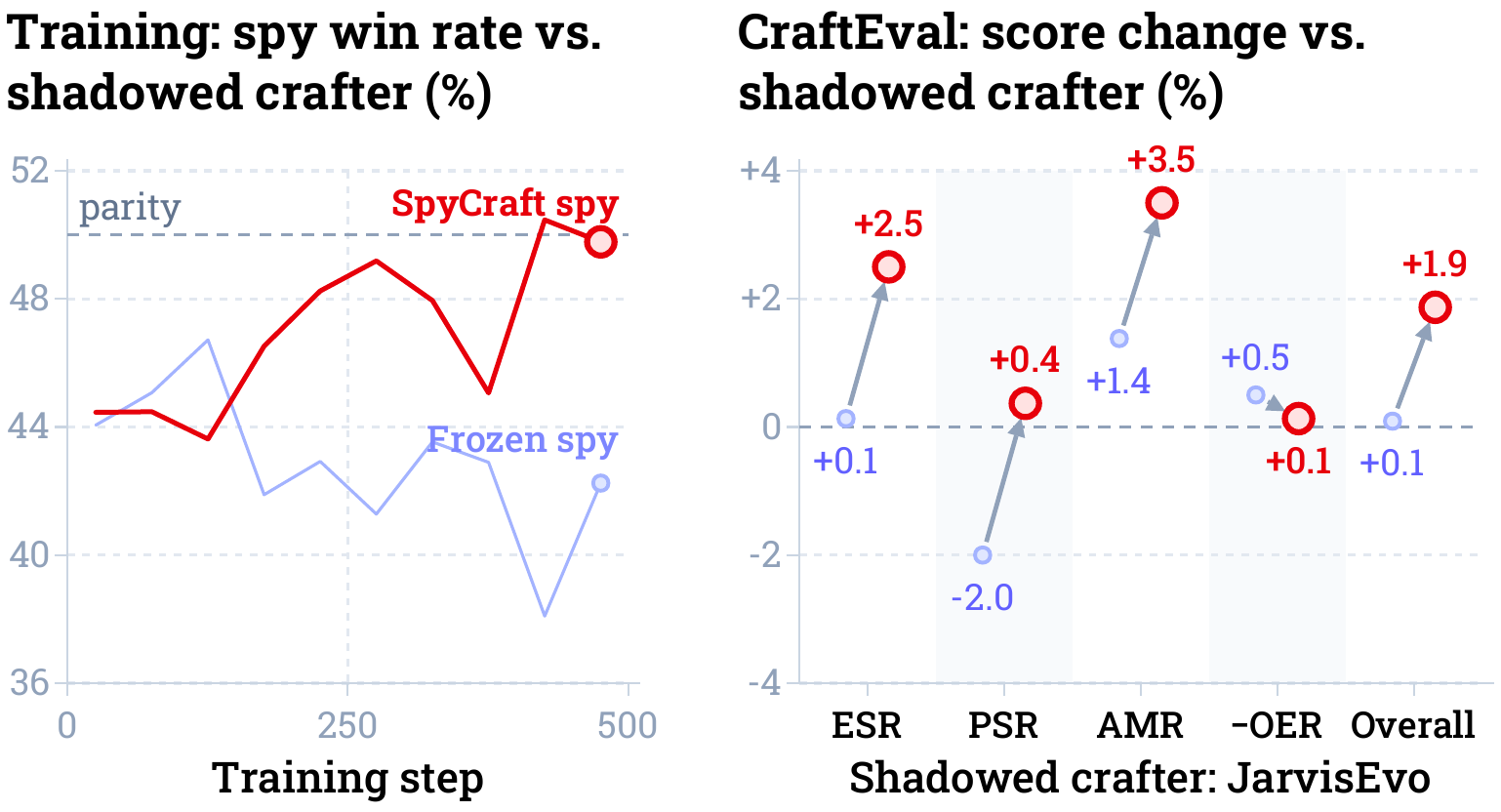}
    \caption{Spy progress during self-play. (a) Training win rate of the spy over its shadowed crafter. (b) CraftEval score change of the spy's edit over the shadowed crafter (JarvisEvo); OER negated.}
    \label{fig:train-eval-spy}
\end{figure}

\begin{figure*}[t]
  \centering
   \includegraphics[width=\linewidth]{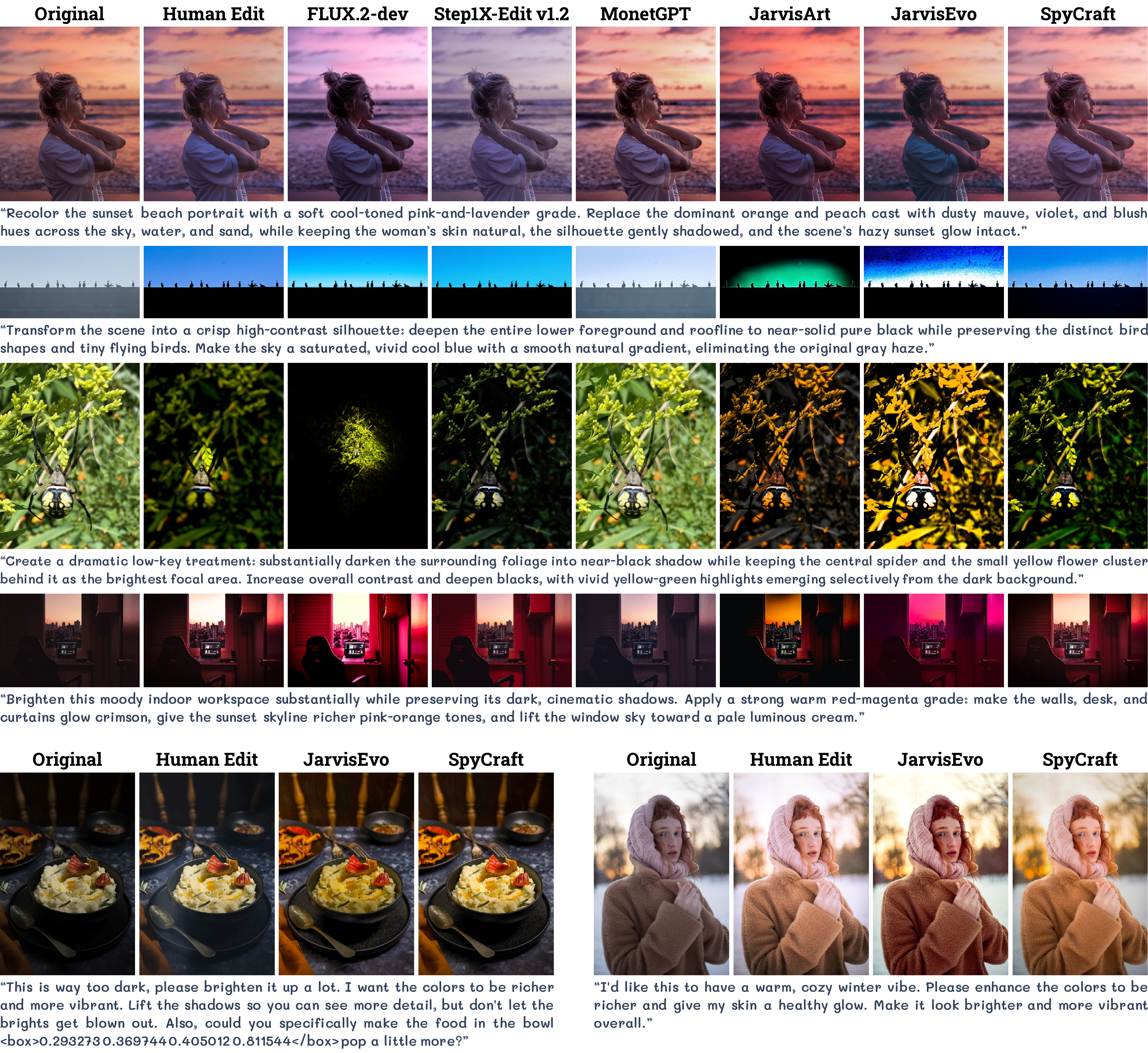}
   \caption{Qualitative comparison on CraftEval (first four rows) and ArtEdit-Bench-Lr (last row).}
   \label{fig:retouch_image}
\end{figure*}

\noindent\textbf{Does the spy improve during self-play? }
We examine the spy's learning progress in Fig.~\ref{fig:train-eval-spy}. As shown in Fig.~\ref{fig:train-eval-spy}(a), the trained spy's win rate against its shadowed crafter increases during self-play, while the frozen spy's generally declines. This suggests that the spy becomes increasingly competitive through training. To further assess its revision ability, we evaluate both spies on the same editing trajectories generated by JarvisEvo. As shown in Fig.~\ref{fig:train-eval-spy}(b), the trained spy improves the shadowed crafter's Overall score by 1.9, compared with 0.1 for the frozen spy, with larger gains in edit success and magnitude agreement. Together, these results show that self-play strengthens the spy's ability to improve upon existing editing trajectories, 
providing an additional capability beyond standalone image retouching.

\subsection{Qualitative Comparison}

Finally, we present qualitative comparisons across diverse image retouching scenarios in Fig.~\ref{fig:retouch_image}. Existing methods often struggle to satisfy multiple editing requirements simultaneously. MonetGPT frequently makes insufficient adjustments, while JarvisArt sometimes introduces unintended color shifts or excessive darkening. FLUX.2-dev produces stronger changes but may alter details that should be preserved. Compared with its base policy JarvisEvo, \textsc{SpyCraft} more faithfully follows editing instructions while avoiding excessive adjustments. In the spider example, it darkens the surrounding foliage while preserving the spider and yellow flowers as focal points, avoiding the excessive highlights seen in JarvisEvo. Similarly, in the winter portrait, it enhances warmth and brightness without introducing JarvisEvo's strong reddish cast.
These examples illustrate how \textsc{SpyCraft} more faithfully follows editing instructions while better preserving visual details.

\section{Conclusion}

We introduce \textsc{SpyCraft}, a self-play framework for improving image retouching agents without expert demonstrations or reference edits. Through an asymmetric-information game based on editing trajectories, crafters and a spy compete and co-evolve through a shared policy. Experiments on two benchmarks show consistent gains over the initial policy and RL baselines. Further analyses highlight the benefits of trajectory-informed competition and role-dependent rewards for improving standalone editing performance. These findings suggest that task-specific competitive games offer a promising direction for extending self-play to broader visual creation tasks.

\clearpage
\setcounter{section}{0}

\renewcommand{\thesection}{\Alph{section}}

\newcommand{\appendixsection}[1]{%
  \section{#1}%
  \addcontentsline{apx}{section}{\protect\numberline{\thesection.}#1}%
}
\newcommand{\appendixsubsection}[1]{%
  \subsection{#1}%
  \addcontentsline{apx}{subsection}{\protect\numberline{\thesubsection.}#1}%
}

\suppressfloats[t]
\section*{Appendix}
\begingroup
\hypersetup{linkcolor=black}
\setcounter{tocdepth}{2}
\makeatletter
\renewcommand{\l@section}[2]{%
  \vspace{0.5em}%
  \@dottedtocline{1}{0em}{1.6em}{\bfseries #1}{\bfseries #2}%
}
\renewcommand{\l@subsection}[2]{%
  \vspace{0.15em}%
  \@dottedtocline{2}{1.6em}{2.4em}{#1}{#2}%
}
\@starttoc{apx}
\makeatother
\endgroup
\vspace{0.8em}

\appendixsection{More Implementation Details}
\label{sec:implement}

\appendixsubsection{Role-Conditioned Advantage Estimation.}

Although crafters and the spy share the same policy, their distinct competitive objectives lead to different reward distributions. A shared baseline may therefore introduce role-dependent offsets in advantage estimation. Following~\cite{liu2026spiral}, we maintain separate exponential moving average (EMA) reward baselines for the two roles.

\noindent\textbf{EMA Updates.} Let $\mathcal{R}_C^{(t)}$ and $\mathcal{R}_S^{(t)}$ denote the crafter and spy rewards collected across all games in training iteration $t$. Starting from $\tilde b_C^{(0)}=\tilde b_S^{(0)}=0$, we update the EMA baselines as
\begin{equation}
\begin{aligned}
\tilde b_C^{(t)}
&= \lambda \tilde b_C^{(t-1)}
 + (1-\lambda)\overline{\mathcal{R}}_C^{(t)},\\
\tilde b_S^{(t)}
&= \lambda \tilde b_S^{(t-1)}
 + (1-\lambda)\overline{\mathcal{R}}_S^{(t)},
\end{aligned}
\end{equation}
where $\overline{\mathcal{R}}$ denotes the mean reward of the corresponding role and $\lambda=0.9$ is the decay rate. We apply bias correction to account for zero initialization:
\begin{equation}
b_C^{(t)}=\frac{\tilde b_C^{(t)}}{1-\lambda^t},
\qquad
b_S^{(t)}=\frac{\tilde b_S^{(t)}}{1-\lambda^t},
\end{equation}
where $t$ denotes the EMA update step.

\noindent\textbf{Advantage Estimation.} At iteration $t$, advantages are computed using the role-specific baselines from previous iterations, as defined in Eq.~\ref{eq:rae} of the main paper. For the first iteration, when no historical baseline is available, we use the mean reward of the same role from other games in the batch. The EMA baselines are updated after computing the current batch's advantages. Each generated token receives its session-level advantage, without additional normalization across roles.

\appendixsubsection{Training and Inference Details}

\noindent\textbf{Training Configuration.}
We initialize \textsc{SpyCraft} from the publicly released JarvisEvo~\cite{lin2026jarvisevo} checkpoint and directly perform self-play reinforcement learning without additional supervised fine-tuning. Both roles are jointly optimized through a shared LoRA adapter, with role-conditioned advantage estimation and KL-regularized PPO-style optimization. Training uses a frozen visual arbiter to provide relative feedback across competing edits. The complete training configuration is provided in Tab.~\ref{tab:training_config}.

\noindent\textbf{Inference Protocol.}
For fair comparison, all JarvisEvo-based models, including \textsc{SpyCraft} and its ablation variants, follow the released JarvisEvo inference protocol. The agent performs up to 10 editing rounds followed by self-evaluation. We use the default decoding settings (temperature 0.7, top-$p$ 0.8, top-$k$ 20), with a maximum of 4,096 generated tokens per round. All tool-based methods use the same Lightroom rendering engine and one sample per test item with a fixed random seed. At inference, \textsc{SpyCraft} operates as a standalone crafter without the spy or arbiter.

\begin{table}[t]
\centering
\renewcommand{\arraystretch}{1.1}
\resizebox{\columnwidth}{!}{%
\begin{tabular}{llc}
\toprule
 & & Value \\
\midrule
\multirow{8}{*}{\textbf{Policy}}
 & Pretrained checkpoint       & JarvisEvo (Qwen3-VL-8B) \\
 & LoRA rank / $\alpha$        & 16 / 16 \\
 & Optimizer                   & AdamW \\
 & Learning rate (LoRA)        & $3\times10^{-5}$ \\
 & Games per batch             & 8 \\
 & Clip ratio (low / high)     & 0.2 / 0.28 \\
 & KL loss coefficient ($\kappa$) & $10^{-3}$ \\
 & EMA baseline decay ($\lambda$)          & 0.9 \\
\midrule
\multirow{7}{*}{\textbf{Game}}
 & Crafters / spies per game   & 3 / 1 \\
 & Max crafter rounds          & 10 \\
 & Rollout temperature         & 0.8 \\
 & Max prompt length           & 16384 \\
 & Max response length         & 8192 \\
 & Invalid-action penalty      & $-1$ \\
 & Crafter bonus weight        & 1/3 \\
\midrule
\multirow{6}{*}{\textbf{Arbiter}}
 & Model                       & Qwen3.8-27B (frozen) \\
 & Judgments per game ($K$)    & 4 \\
 & Temperature                 & 0.8 \\
 & Max prompt length           & 12288 \\
 & Max response length         & 12288 \\
 & Image max pixels            & $1024 \times 1024$ \\
\bottomrule
\end{tabular}%
}
\caption{Hyperparameters of \textsc{SpyCraft} self-play training.
No supervised fine-tuning is performed; training starts directly
from the released JarvisEvo checkpoint.}
\label{tab:training_config}
\end{table}

\appendixsection{Further Analyses}

\begin{figure}[t]
    \centering
    \includegraphics[width=\linewidth]{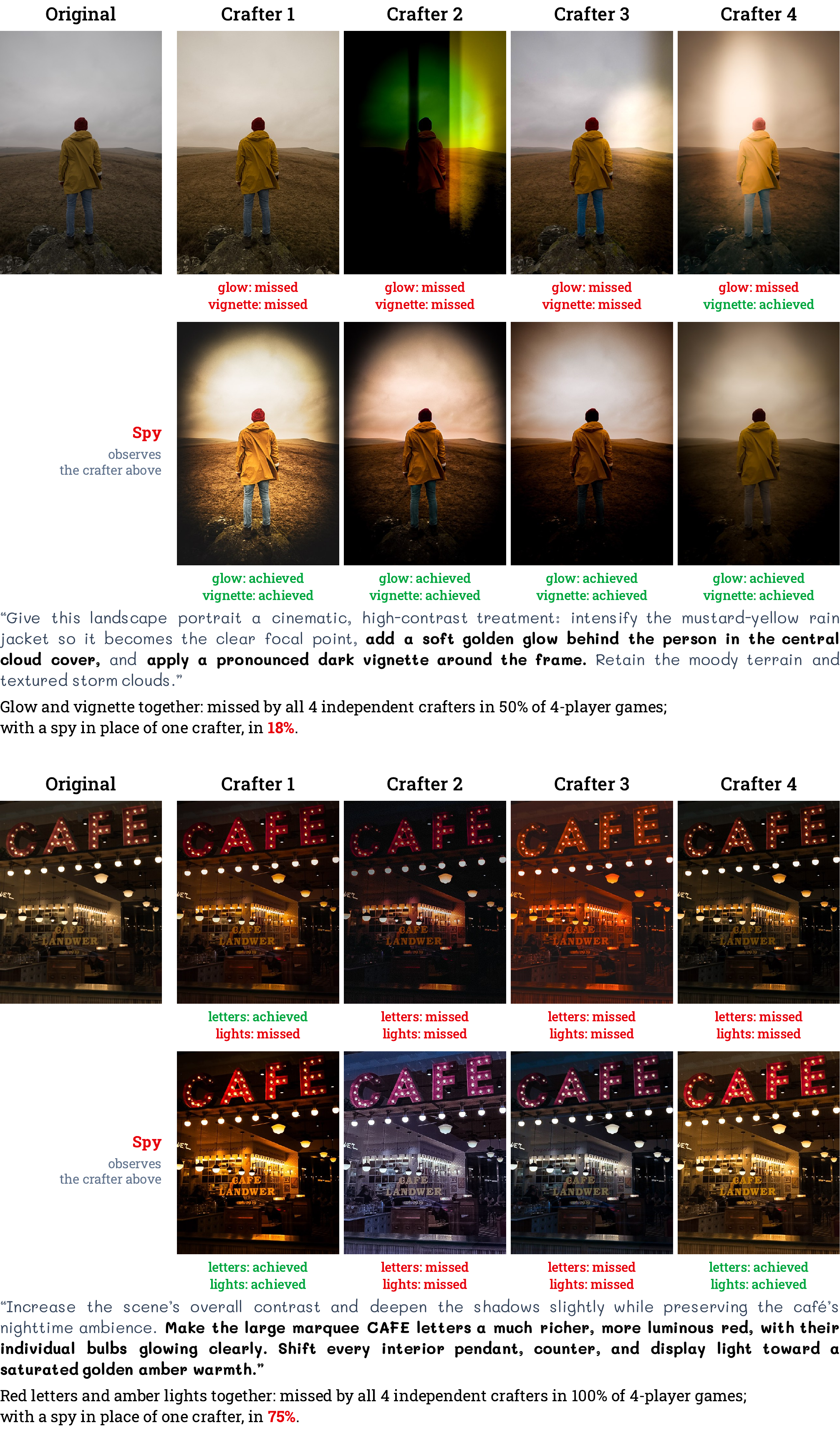}
    \caption{A spy breaks failures shared by independent crafters. Top: four JarvisEvo crafters all miss the requirements in bold. Bottom: an untrained spy generates competing edits conditioned on each crafter's trajectory. Below each example: the share of 4-player games in which no participant succeeds, with four crafters vs. with a spy in place of one crafter.}
    \label{fig:supp_motivating}
\end{figure}

\begin{figure}[t]
    \centering
    \includegraphics[width=\linewidth]{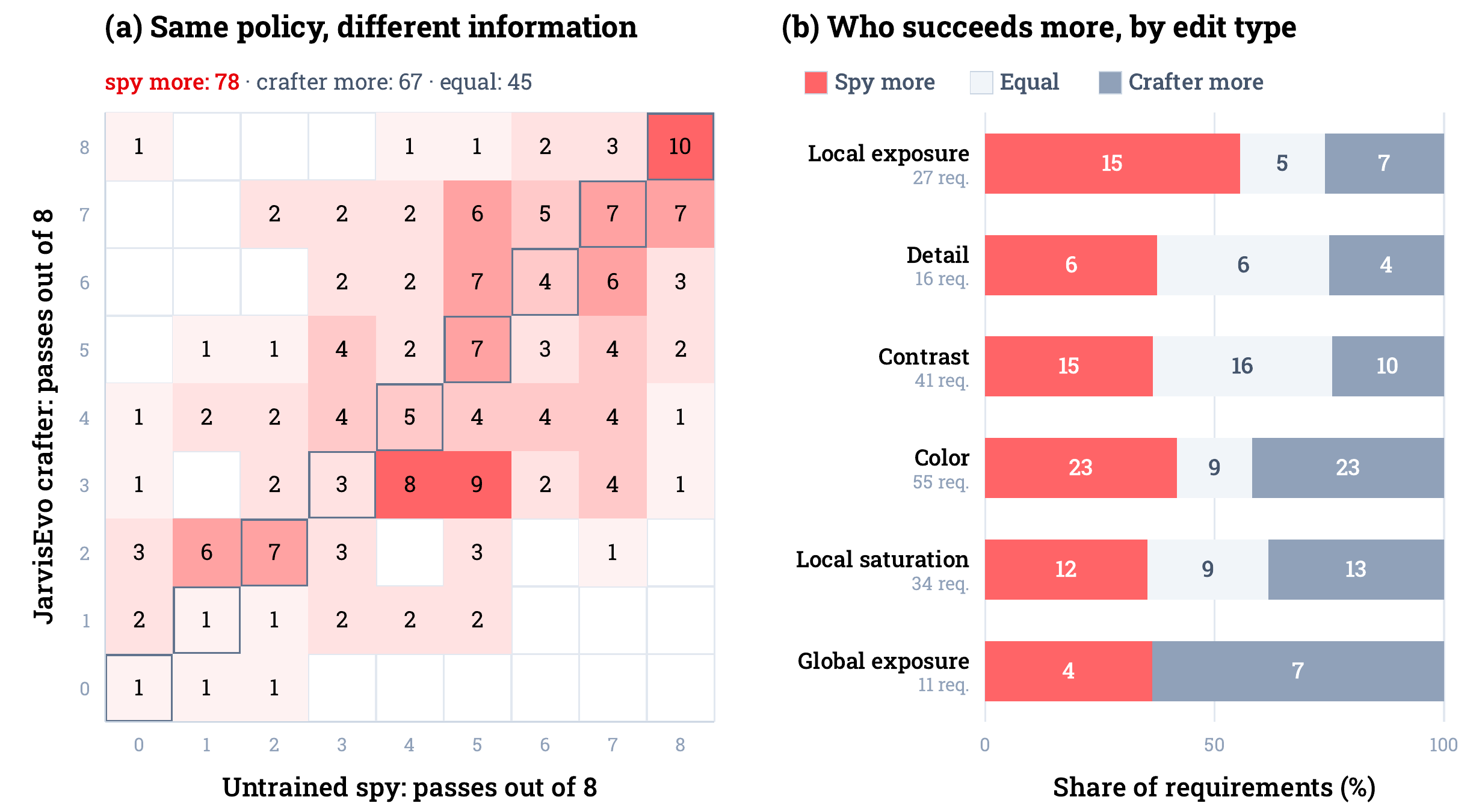}
    \caption{Requirement-level success patterns across eight rollouts. (a) The same base policy exhibits distinct success patterns in independent and trajectory-informed editing. (b) Breakdown of (a) by edit type, showing complementary strengths of the spy and crafter.}
    \label{fig:supp_whatlearn_heatmaps}
\end{figure}

\begin{table}[t]
\centering
\resizebox{\columnwidth}{!}{%
\begin{tabular}{lrccccc}
\toprule
 & & \multicolumn{2}{c}{Before (\%)} & \multicolumn{3}{c}{Gain (pp)} \\
\cmidrule(lr){3-4}\cmidrule(lr){5-7}
Edit Type & \# & Crafter & Spy & Crafter & Spy & GRPO \\
\midrule
Local exposure   & 27 & 54.2 & \textbf{67.8} & \textbf{+17.1} & +2.4 & +8.3 \\
Detail           & 16 & 75.8 & \textbf{82.5} & \textbf{+10.2} & +8.0 & +4.7 \\
Contrast         & 41 & 67.1 & \textbf{72.1} & \textbf{+6.1}  & +4.3 & +6.4 \\
\midrule
Local saturation & 33 & \textbf{65.2} & 57.7 & +3.0 & \textbf{+11.3} & +3.8 \\
Global exposure  & 11 & \textbf{61.4} & 49.0 & +9.1 & \textbf{+18.0} & +11.4 \\
\midrule
Color            & 55 & 42.3 & 41.4 & +6.1 & +8.3 & +5.9 \\
\midrule
All              & 190 & 57.8 & 59.2 & +7.9 & +7.8 & +6.6 \\
\bottomrule
\end{tabular}%
}
\caption{Complementary editing strengths before self-play and role-specific improvements after training (pass@1 on
40 CraftEval samples). GRPO: gain of the crafter trained with symmetric GRPO on the same data and referee. \textbf{Bold} highlights the higher value between the two self-play roles. All includes 7 requirements of other types.}
\label{tab:supp_role_categories}
\end{table}

\appendixsubsection{Asymmetry-Induced Behavioral Diversity}
We examine how information-asymmetric competition differs from independent editing. We select 40 CraftEval samples on which JarvisEvo fails at least one editing requirement, covering 190 atomic requirements. For each sample, the same base policy generates eight independent crafter rollouts and eight spy rollouts, each conditioned on one crafter trajectory, and every output is graded with the CraftEval rubrics (Sec.~\ref{sec:rurbics}).

\noindent\textbf{Same policy, different editing behavior.}
Observing a trajectory changes how the policy edits. As shown in Fig.~\ref{fig:supp_whatlearn_heatmaps}(a), the untrained spy succeeds more often on 78 requirements and independent crafters on 67; only 45 requirements (24\%) show equal success. The two roles have complementary strengths (Fig.~\ref{fig:supp_whatlearn_heatmaps}(b) and Tab.~\ref{tab:supp_role_categories}): the spy is stronger on local exposure, detail, and contrast, while crafters are stronger on local saturation and global exposure. They also fail differently: crafters more often overshoot a requested adjustment, whereas spies more often undershoot it. Fig.~\ref{fig:supp_motivating} shows the effect on shared failures. When all four independent crafters miss a requirement, a spy conditioned on their trajectories often recovers it, reducing the share of 4-player games in which no participant succeeds from 50\% to 18\% in the landscape example and from 100\% to 75\% in the caf\'e example. Information asymmetry thus turns one policy into two complementary editors, and each game contains successful edits that independent rollouts of the same policy miss.

\appendixsubsection{What Does the Policy Learn from Self-Play?}

\noindent\textbf{Learning from the other role.}
Self-play exploits these complementary behaviors through role-dependent competition and a shared policy. As shown in Tab.~\ref{tab:supp_role_categories}, the crafter and spy achieve similar overall gains, but each improves most where the other role was initially stronger: the crafter on local exposure, detail, and contrast, and the spy on local saturation and global exposure. Compared with a crafter trained by symmetric GRPO on the same data and referee, the \textsc{SpyCraft} crafter gains substantially more on local exposure (+17.1 vs.\ +8.3) and detail (+10.2 vs.\ +4.7), the two categories with the largest initial spy advantage, while gains on the remaining categories are similar. The skills the spy exhibits are transferred to the crafter through the shared policy, beyond what symmetric training provides.

\begin{figure}[t]
    \centering
    \includegraphics[width=\linewidth]{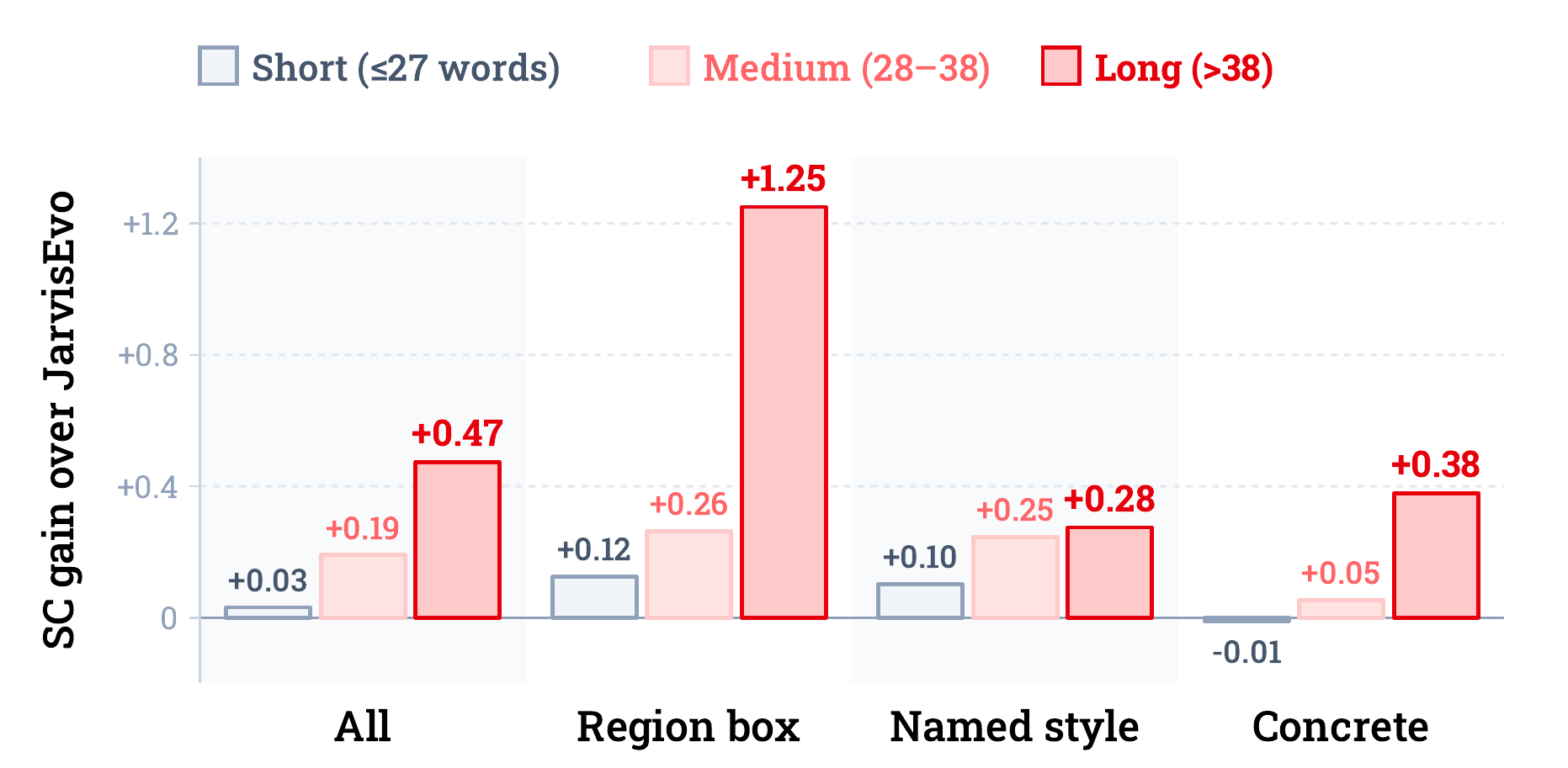}
    \caption{Semantic Consistency (SC) gains of \textsc{SpyCraft} over JarvisEvo on ArtEdit-Bench-Lr, grouped by instruction length and category.}
    \label{fig:artedit_length}
\end{figure}

\noindent\textbf{Handling long, multi-part instructions.}
On ArtEdit-Bench-Lr~\cite{lin2026jarvisevo}, which contains long multi-part requests, named styles, and region-box instructions, the gains of \textsc{SpyCraft} grow with instruction length. As shown in Fig.~\ref{fig:artedit_length}, the SC improvement over JarvisEvo rises from 0.03 for short requests to 0.47 for long ones. The trend holds within region-box, named-style, and concrete-adjustment instructions, with the largest gain on long region-box requests, and low-scoring outputs (SC~$\leq$~6) on long instructions drop from 13 to 4. Self-play particularly strengthens the handling of complex requests that require coordinating several adjustments.

\appendixsection{Additional Evaluation}

\appendixsubsection{Evaluation under an Alternative Protocol}
To examine whether our improvements hold under a different evaluation protocol, we additionally evaluate CraftEval using VIEScore~\cite{ku2024viescore} with GPT-6.1-sol. As shown in Tab.~\ref{tab:crafteval-viescore}, \textsc{SpyCraft} achieves the highest Semantic Consistency and Overall score among non-proprietary methods, improving over JarvisEvo by 0.373 and 0.290, respectively. These results confirm that \textsc{SpyCraft}'s improvements remain consistent under an alternative evaluation protocol, beyond the proposed rubric-based metrics. \textsc{SpyCraft} also has the lowest L1 and L2 distances to the expert edits among non-proprietary methods, indicating outputs closest to human retouching.

\begin{figure*}[t]
  \centering
   \includegraphics[width=\linewidth]{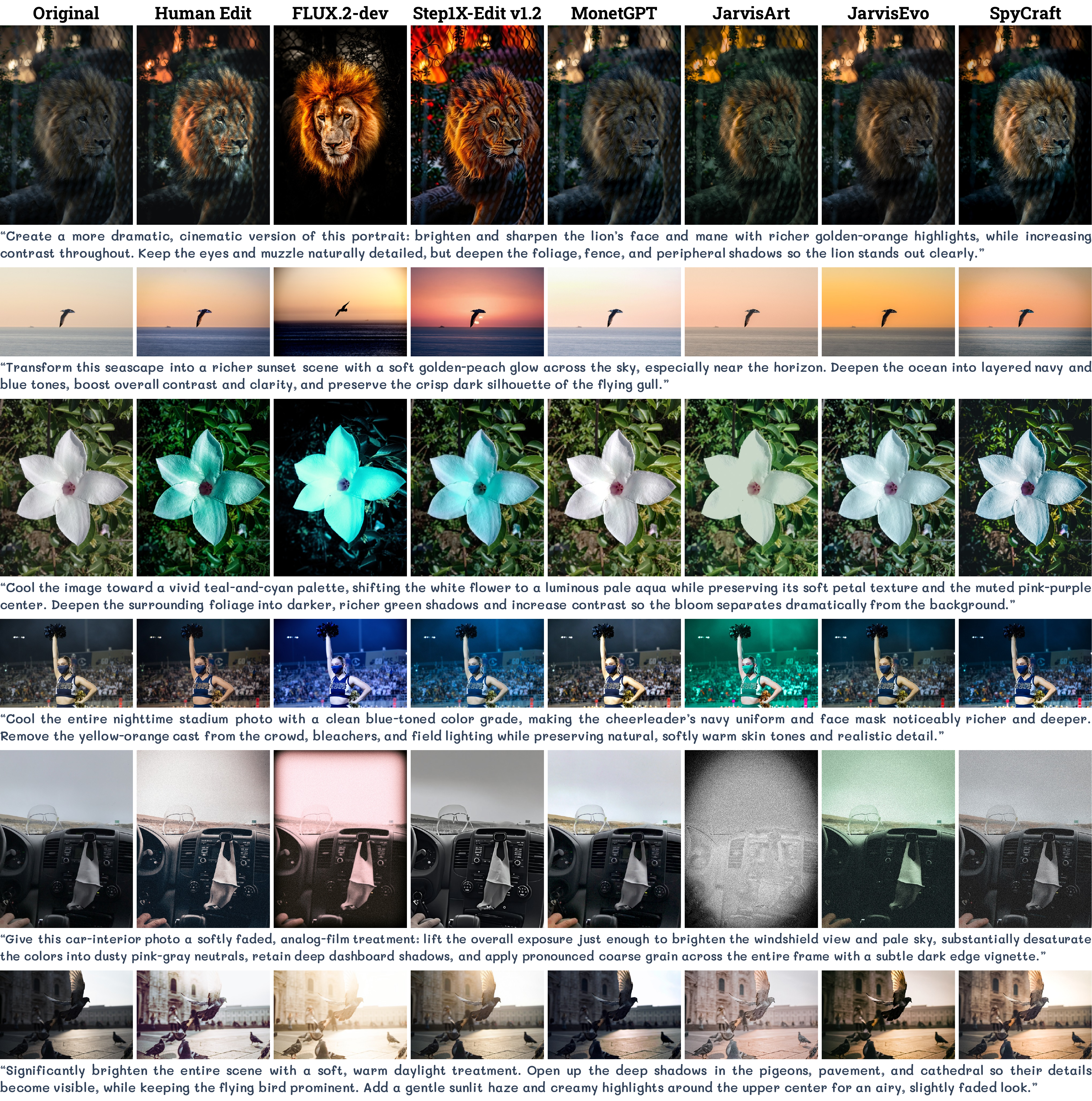}
   \caption{Additional qualitative comparisons on CraftEval. Each row shows one case: the original image, the human edit, the outputs of the baselines, and SpyCraft (Ours). The instruction for each case is printed below its row.}
   \label{fig:crafteval2}
\end{figure*}

\begin{figure*}[t]
  \centering
   \includegraphics[width=\linewidth]{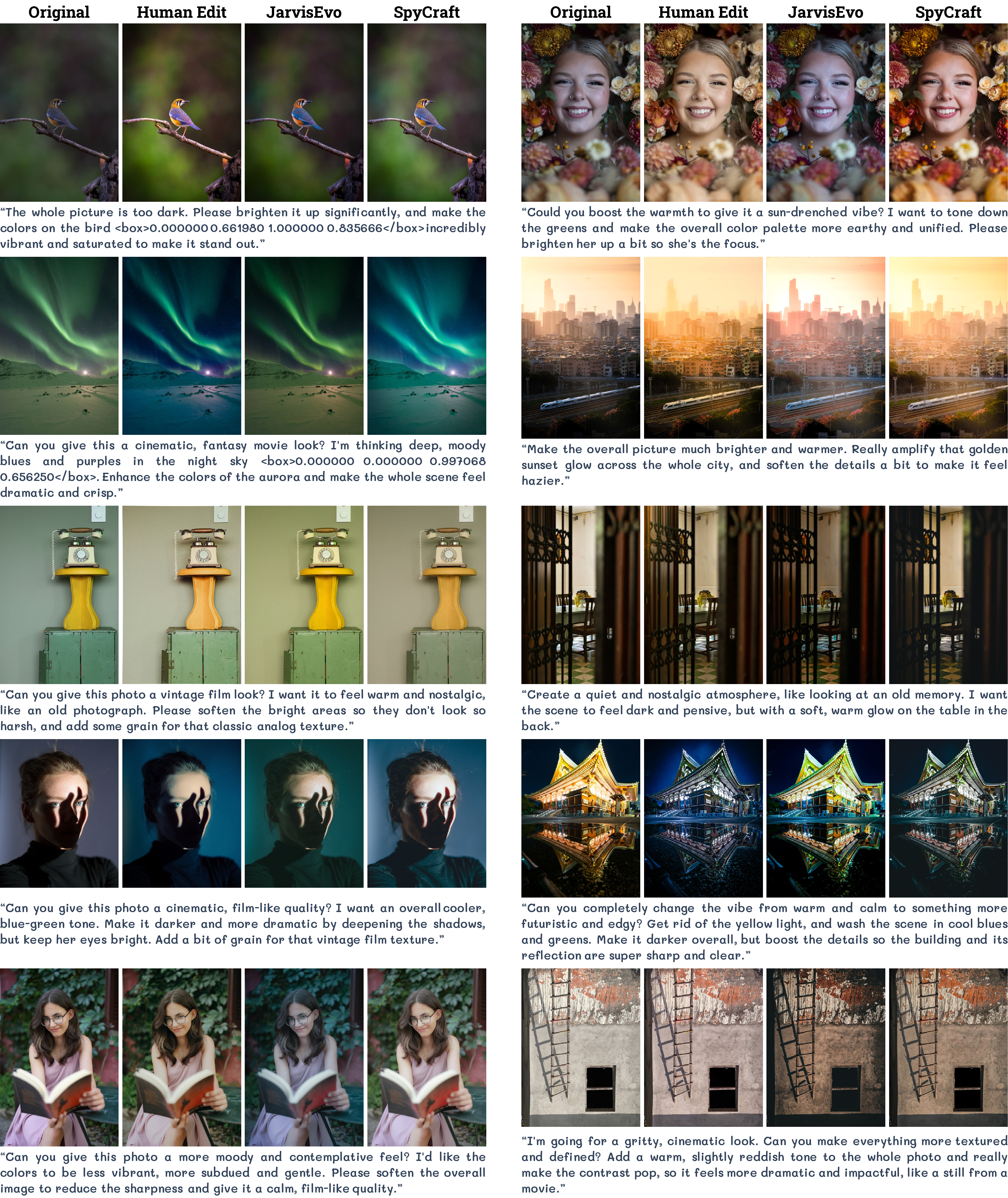}
   \caption{Additional qualitative comparisons on ArtEdit-Bench-Lr. Each group shows one case: the original image, the human edit, JarvisEvo, and SpyCraft (Ours), with the instruction printed below.}
   \label{fig:artedit2}
\end{figure*}

\appendixsubsection{More Qualitative Results}
We provide additional qualitative comparisons on CraftEval and ArtEdit-Bench-Lr in Figs.~\ref{fig:crafteval2} and~\ref{fig:artedit2}, respectively.
On CraftEval, existing methods often struggle to balance the requested adjustments with the preservation of visual details. FLUX.2-dev and Step1X-Edit v1.2 sometimes introduce excessive color changes, while MonetGPT frequently makes insufficient adjustments. In the lion example, \textsc{SpyCraft} enhances the warm highlights on the face and mane while preserving natural details and darker surroundings. In the flower example, it achieves the desired pale aqua tone while retaining petal texture and the pink-purple center, avoiding the excessive cyan shift. Similarly, in the stadium example, \textsc{SpyCraft} produces a cooler blue-toned appearance without introducing the strong color casts observed in some competing methods.

On ArtEdit-Bench-Lr, \textsc{SpyCraft} demonstrates improved control over color grading and adjustment strength compared with its base policy, JarvisEvo. In the warm portrait example, it produces a more natural sunlit appearance, while JarvisEvo retains a noticeable cool cast. For the city sunset, \textsc{SpyCraft} better captures the requested golden warmth, avoiding the pinkish tone introduced by JarvisEvo. In the nighttime architecture example, it achieves a darker blue-green cinematic grade while preserving architectural details and reflections. These comparisons further illustrate how \textsc{SpyCraft} more faithfully follows diverse editing instructions while maintaining the original image content.

\begin{table}[t]
\centering
\renewcommand{\arraystretch}{1.1}
\resizebox{\columnwidth}{!}{
\begin{tabular}{lccccc}
\toprule
Method &
$L1_{\times 10^{2}}\downarrow$ &
$L2_{\times 10^{3}}\downarrow$ &
SC $\uparrow$ & PQ $\uparrow$ & O $\uparrow$ \\
\midrule
\textcolor{gray!60}{GPT-Image-2.5}~\cite{openai2026introducingimages25}
& \textcolor{gray!60}{10.44}
& \textcolor{gray!60}{21.76}
& \textcolor{gray!60}{8.833}
& \textcolor{gray!60}{9.389}
& \textcolor{gray!60}{9.040} \\
\textcolor{gray!60}{Nano Banana Pro}~\cite{google2025nanobananapro_card}
& \textcolor{gray!60}{8.77}
& \textcolor{gray!60}{15.87}
& \textcolor{gray!60}{8.767}
& \textcolor{gray!60}{9.826}
& \textcolor{gray!60}{9.248} \\
\midrule
InstructPix2Pix~\cite{brooks2023instructpix2pix}
& 13.96 & 38.32 & 5.645 & 8.008 & 6.548 \\
FLUX.2-dev~\cite{flux-2-2025}
& 15.55 & 45.11 & 7.471 & 9.195 & 8.228 \\
Step1X-Edit v1.2~\cite{liu2025step1x}
& 11.29 & 24.74 & \underline{7.635} & 9.170 & 8.331 \\
\midrule
MonetGPT~\cite{dutt2025monetgpt}
& 12.86 & 31.83 & 5.156 & \textbf{9.931} & 6.906 \\
JarvisArt~\cite{lin2026jarvisart}
& 11.10 & 27.50 & 7.194 & 9.695 & 8.250 \\
JarvisEvo~\cite{lin2026jarvisevo}
& \underline{10.31} & \underline{21.81}
& 7.414 & 9.808 & \underline{8.431} \\
\textbf{\textsc{SpyCraft} (Ours)}
& \textbf{9.62} & \textbf{18.93}
& \textbf{7.787} & \underline{9.884} & \textbf{8.721} \\
\bottomrule
\end{tabular}
}
\caption{Quantitative comparisons under the VIEScore by GPT-6.1-sol~\cite{openai2026gpt61sol}.
SC and PQ denote semantic consistency and perceptual quality,
respectively, while O denotes the overall score. L1 and L2 are pixel distances to the expert edit (lower is better).
Among non-proprietary methods, the best and second-best results
are highlighted in \textbf{bold} and \underline{underlined}, respectively.}
\label{tab:crafteval-viescore}
\end{table}

\appendixsubsection{Human Evaluation}

\begin{figure}[t]
    \centering
    \includegraphics[width=\linewidth]{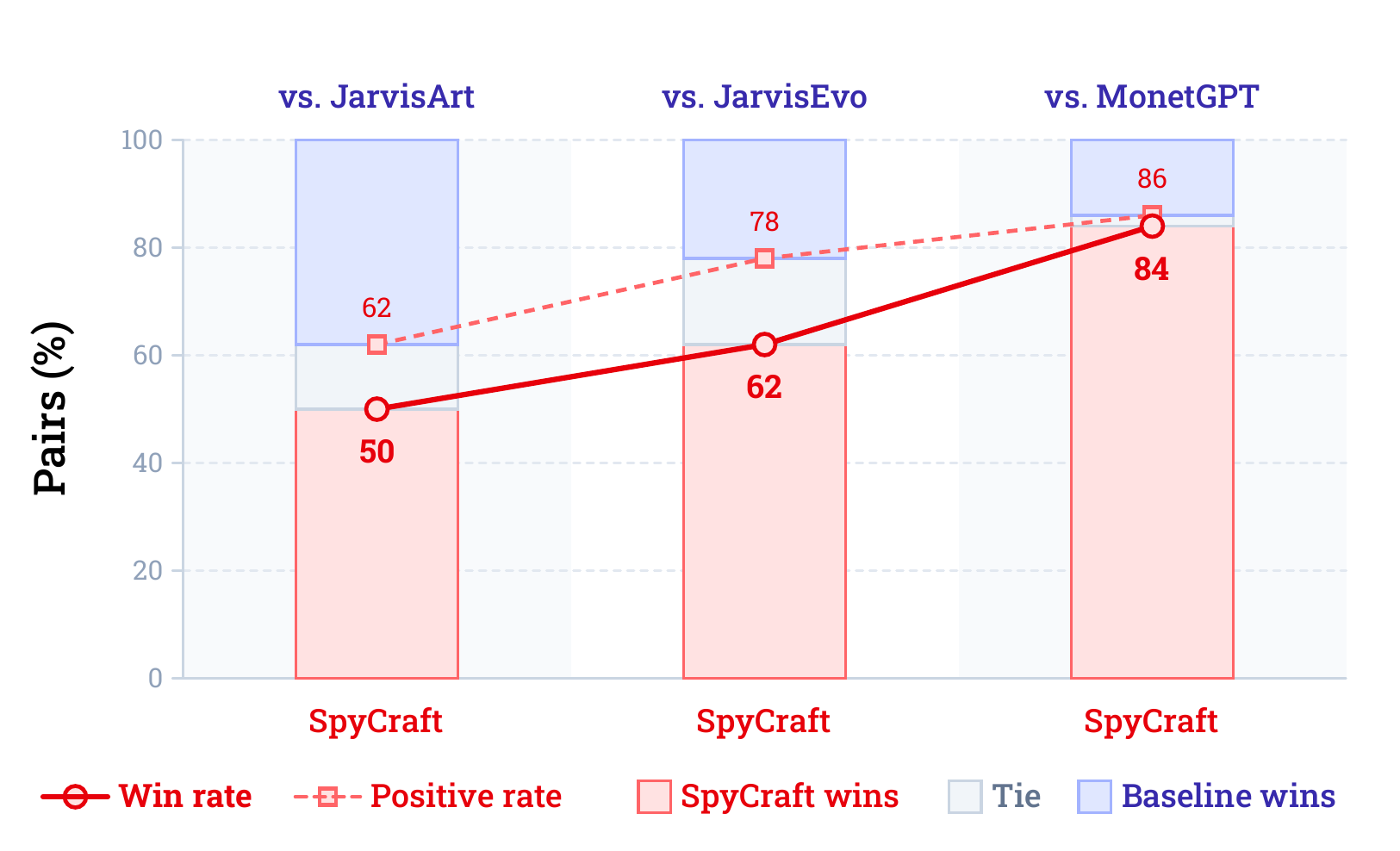}
    \caption{Pairwise human preference between \textsc{SpyCraft} and three tool-based retouching agents on 50 CraftEval samples. Positive rate counts wins and ties.}
    \label{fig:supp_human_eval}
\end{figure}

\begin{figure*}[t]
  \centering
  \includegraphics[width=\textwidth]{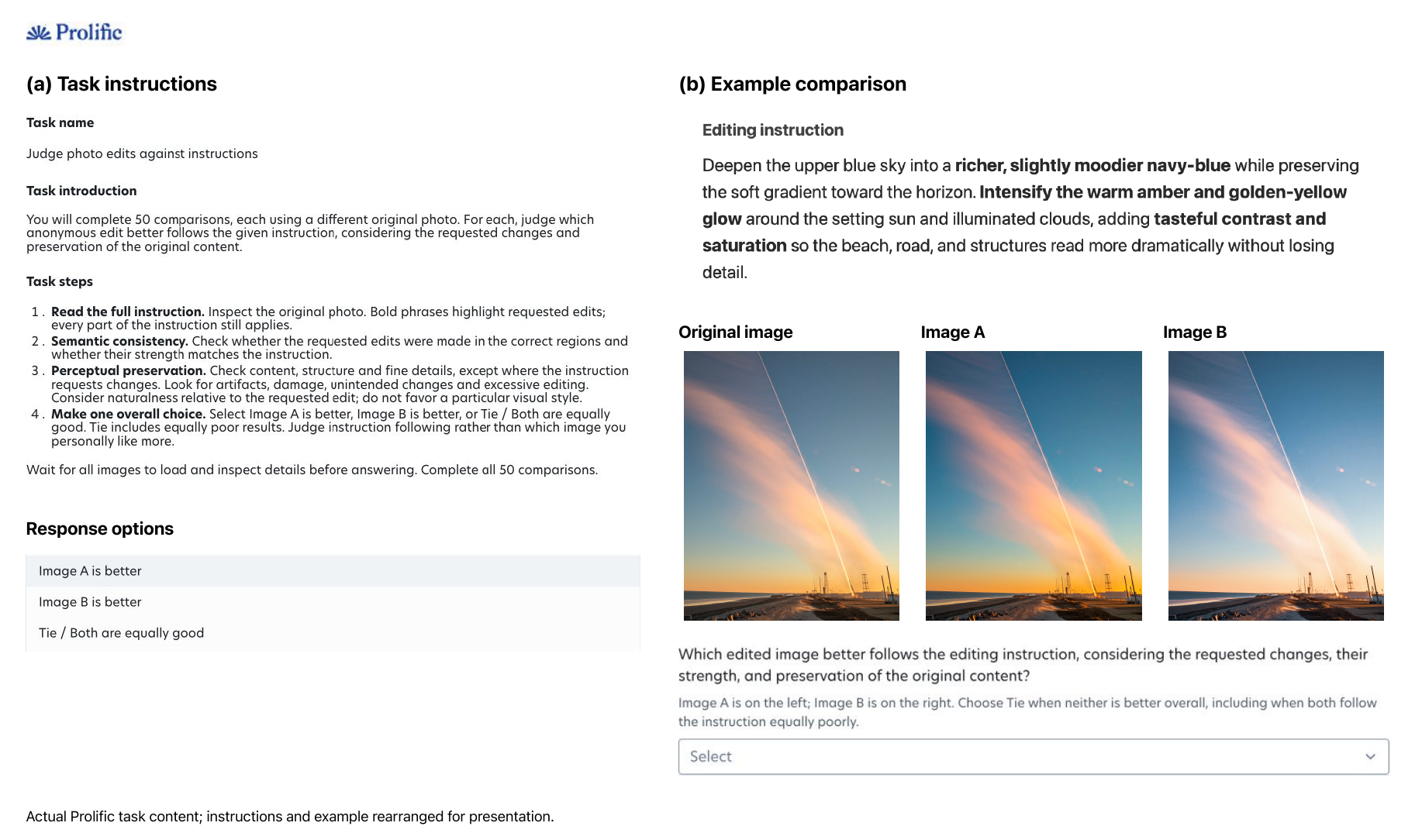}
  \caption{Human evaluation interface on Prolific. (a) Task instructions and response options. (b) Example of a blind pairwise comparison with anonymized editing results.}
  \label{fig:prolific}
\end{figure*}

We randomly sample 50 of the 200 CraftEval items and conduct blind pairwise comparisons between \textsc{SpyCraft} and three tool-based retouching agents: JarvisArt, JarvisEvo, and MonetGPT. We recruit participants through Prolific at a rate of \$8 per hour. Comparisons are distributed across questionnaires so that each participant sees every source image only once. As shown in Fig.~\ref{fig:prolific}, participants view the source image, editing instruction, and two anonymized outputs with randomized left-right placement, judging instruction following, adjustment strength, and content preservation. Each comparison receives three independent judgments, aggregated by majority vote, with no majority counted as a tie. Fig.~\ref{fig:supp_human_eval} shows that \textsc{SpyCraft} is preferred over JarvisArt, JarvisEvo, and MonetGPT in 50\%, 62\%, and 84\% of comparisons, respectively, versus 38\%, 22\%, and 14\% for the corresponding baselines. We notice that JarvisArt is a closer competitor in the human study despite scoring lower than JarvisEvo on the full CraftEval benchmark. This is consistent with the rubric-based evaluation on the same 50 samples, where JarvisArt scores higher than JarvisEvo on 22 samples and lower on 18.

\appendixsection{{Data Construction and Curation}}
We first collect 10,726 real-world photo retouching examples edited in Lightroom, each consisting of an original photograph and its human-retouched version. From this pool, we sample 5,000 examples for self-play training and 200 held-out examples for CraftEval.

\begin{figure*}[t]
  \centering
   \includegraphics[width=\linewidth]{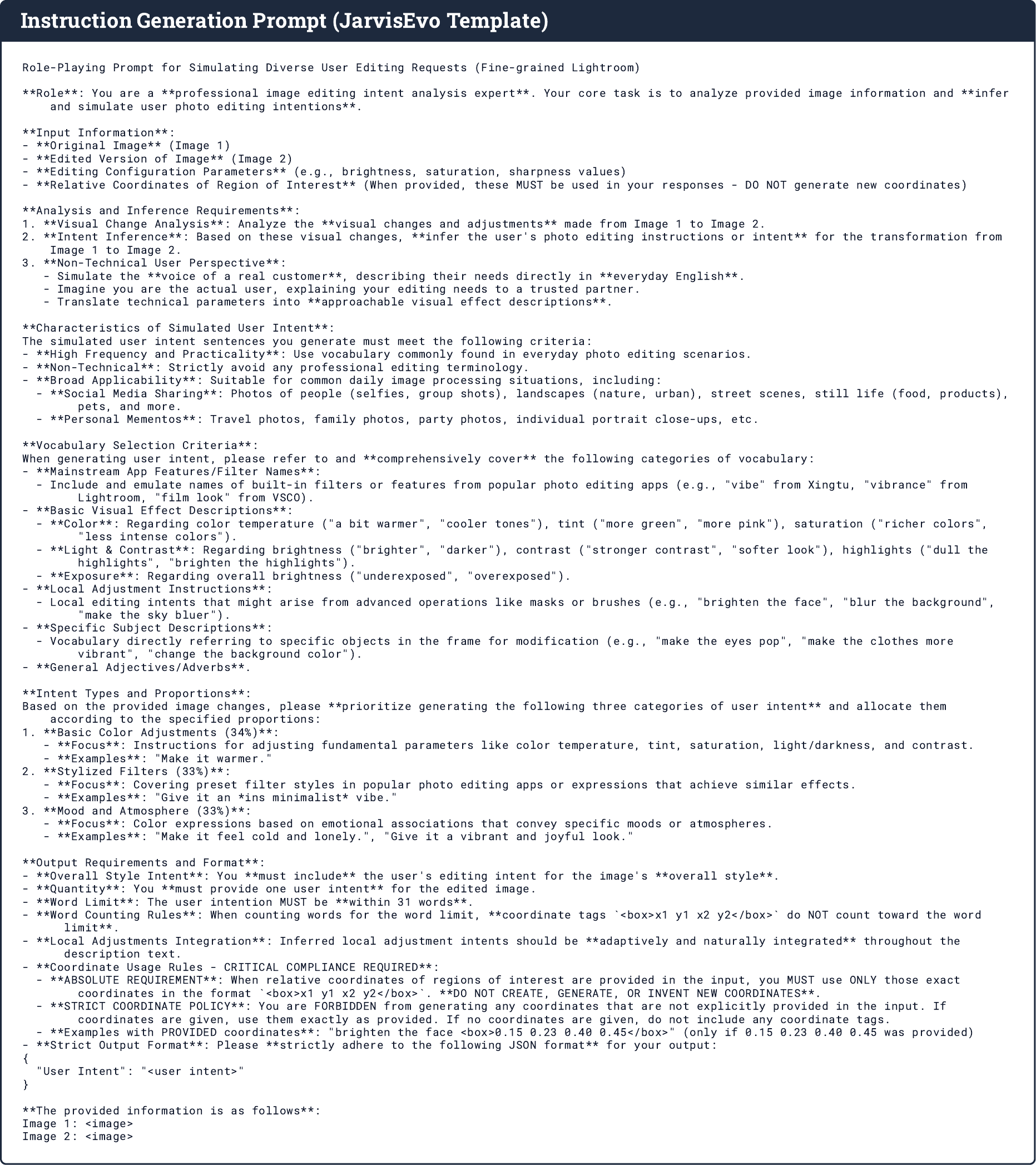}
   \caption{Prompt for generating the initial user instructions from an image pair, following the role-playing template of JarvisEvo~\cite{lin2026jarvisevo}.}
   \label{fig:instruction_temp1}
\end{figure*}

\begin{figure*}[t]
  \centering
   \includegraphics[width=\linewidth]{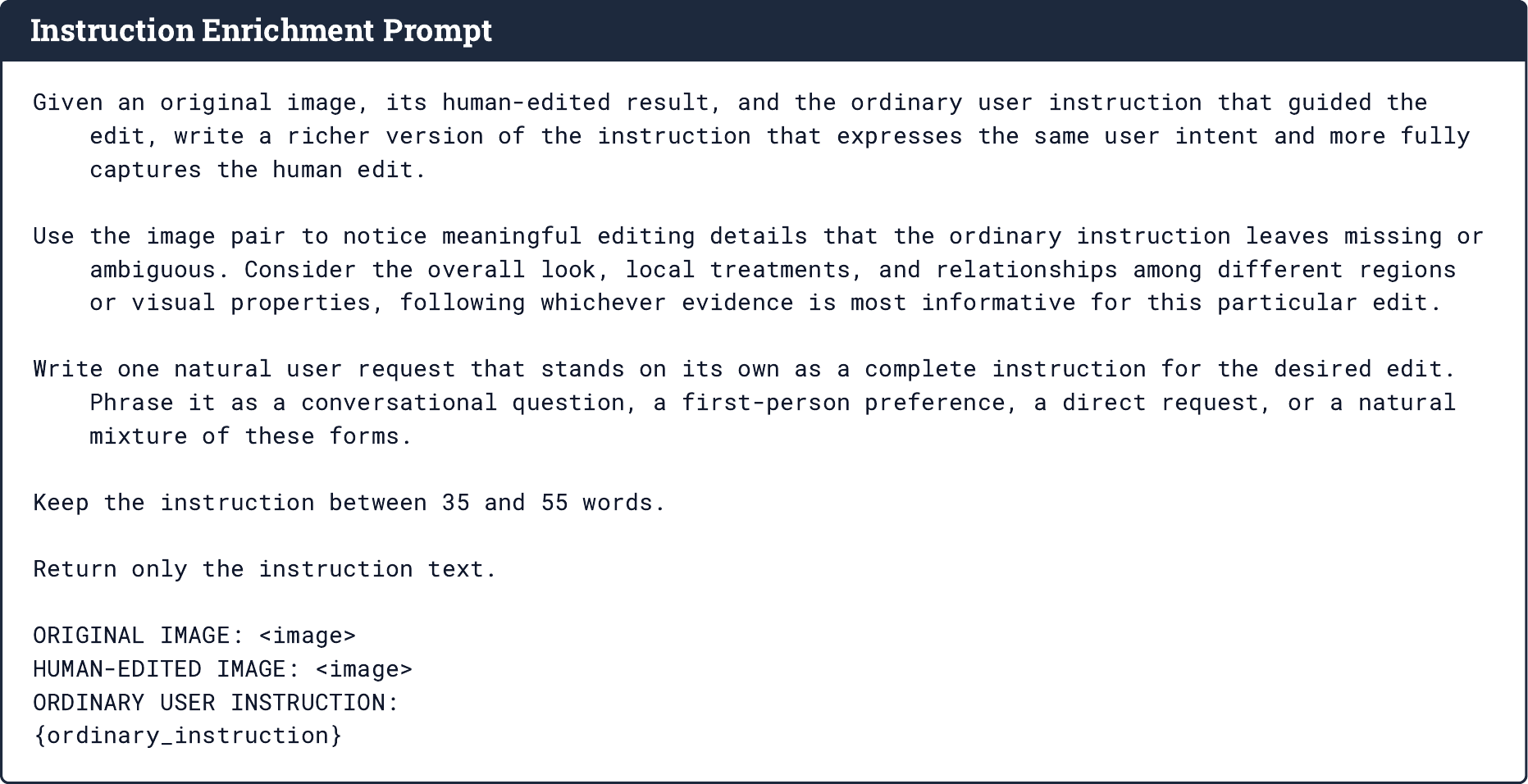}
   \caption{Prompt for instruction enrichment. Given the original image, its human edit and the initial instruction, the model rewrites the instruction to express the same intent while more fully capturing the human edit.}
   \label{fig:instruction_temp2}
\end{figure*}

Following JarvisEvo~\cite{lin2026jarvisevo}, we first use an MLLM to infer natural-language editing instructions from the before-and-after image pairs. Specifically, we adopt a role-playing prompt that asks the model to analyze the visual differences between the two images and express the inferred editing intent from an everyday user's perspective, as shown in Fig.~\ref{fig:instruction_temp1}. The generated instructions describe the desired overall appearance, such as color grading, brightness, and atmosphere, while incorporating local adjustments when applicable. This process converts real-world human edits into instruction-following tasks without requiring access to the original editing parameters or trajectories.
However, these initial instructions are often brief and may omit subtle but important changes visible in the human-retouched results. To improve their specificity, we further use GPT-5.6-terra~\cite{openai2026gpt56terra} to enrich each instruction based on the source image, human-retouched result, and initial instruction. As shown in Fig.~\ref{fig:instruction_temp2}, the enrichment prompt encourages the model to preserve the original editing intent while describing additional visual details, including the desired adjustment strength, region-specific changes, and relationships between different visual attributes. This produces more comprehensive, natural user requests that better reflect the human edits and provide clearer editing objectives. 

We perform automated checks for annotation validity, including output format, instruction length, and missing or duplicate annotations. For CraftEval, we additionally manually review the instructions and revise requests involving unsupported generative modifications into feasible color, tone, and lighting adjustments. During self-play, only the source images and generated instructions are used; human-retouched images are never provided as training targets or reward references.

\appendixsection{CraftEval Construction and Evaluation}
\label{sec:rurbics}

\begin{figure*}[t]
  \centering
   \includegraphics[width=0.99\linewidth]{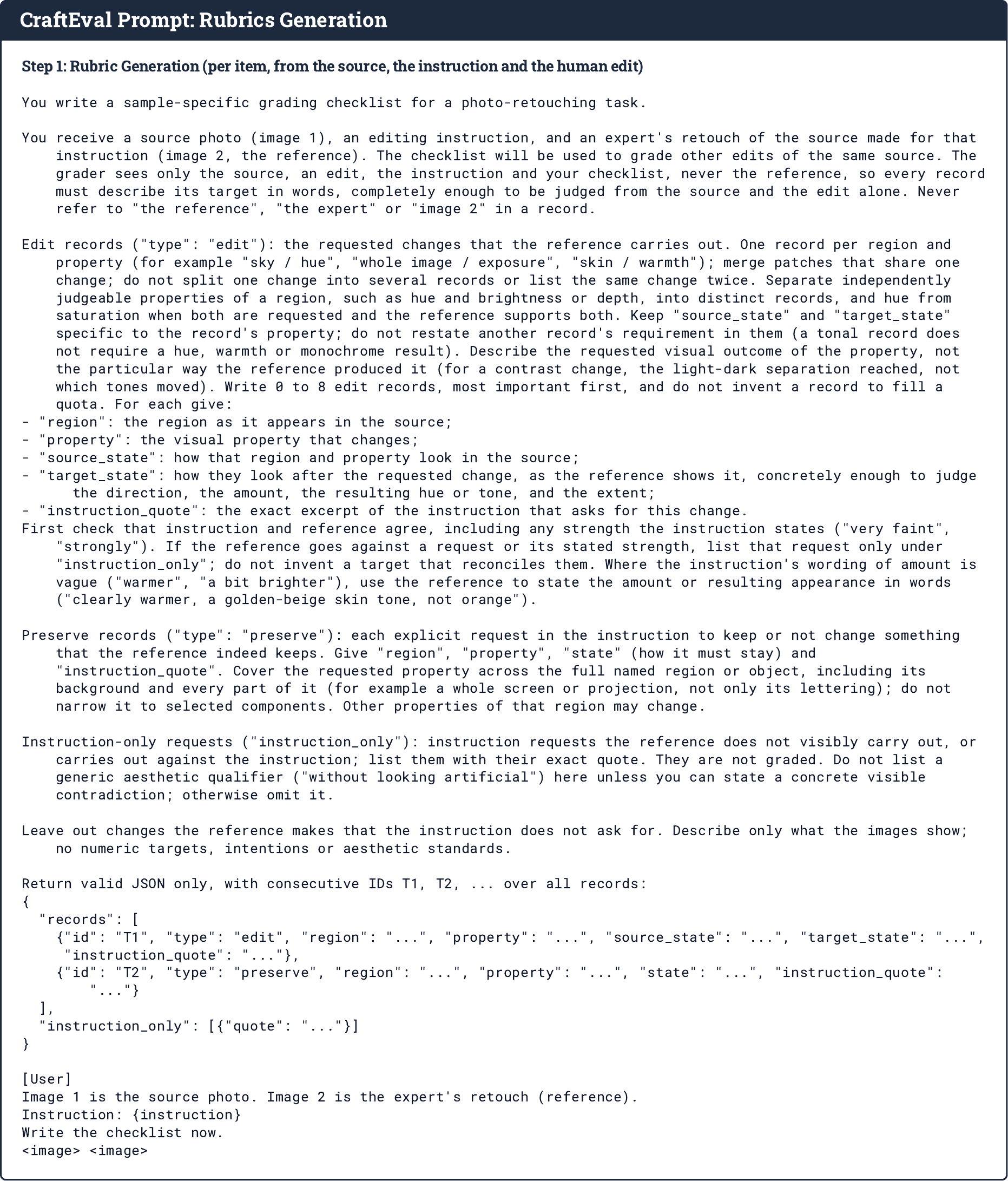}
   \caption{CraftEval prompt for rubrics generation (GPT-6.1-sol). For each item, the judge writes rubric records from the source image, the instruction and the human edit; the records describe each requested change and each explicit preservation request in words, so that edits can be graded without the human edit.}
   \label{fig:rubrics_prompt}
\end{figure*}

\noindent\textbf{Rubric Construction.}
For each CraftEval sample, GPT-6.1-sol constructs a rubric from the source image, editing instruction, and expert retouch (Fig.~\ref{fig:rubrics_prompt}). Each rubric contains two types of atomic requirements: \emph{edit records}, specifying target changes in region, visual property, and appearance, and \emph{preservation records}, specifying attributes that should remain unchanged. These requirements are grounded in the instruction and expert retouch, and the resulting rubric is shared across all evaluated methods.

\begin{figure*}[t]
  \centering
   \includegraphics[width=0.99\linewidth]{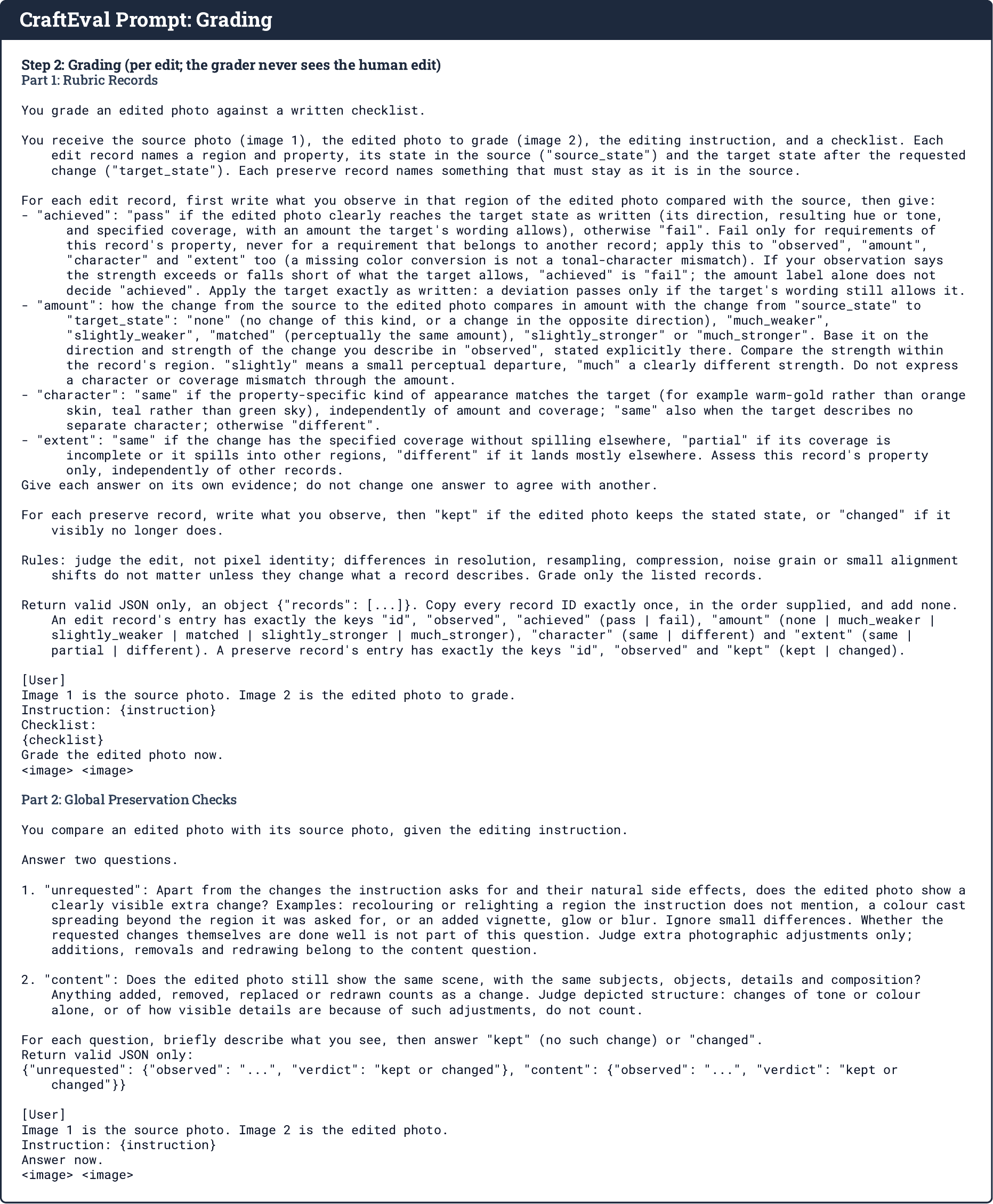}
   \caption{CraftEval prompt for grading (GPT-6.1-sol). The judge grades one edit at a time and never sees the human edit. Part 1 grades the rubric records, which cover what the instruction requests; Part 2 checks for changes outside them, namely unrequested adjustments and altered scene content, and counts toward PSR.}
   \label{fig:grading_prompt}
\end{figure*}

\noindent\textbf{Grading Protocol.}
A separate GPT-6.1-sol grading pass evaluates each output using the source image, instruction, and rubric, without access to the expert retouch (Fig.~\ref{fig:grading_prompt}). For each edit record, the grader determines whether the requested change is achieved and assigns an adjustment-strength label from six levels: \emph{none}, \emph{much weaker}, \emph{slightly weaker}, \emph{matched}, \emph{slightly stronger}, and \emph{much stronger}. Preservation records are evaluated as \emph{kept} or \emph{changed}. Two additional checks, \emph{no unrequested change} and \emph{content unchanged}, are included for every output.

\begin{figure*}[t]
  \centering
   \includegraphics[width=\linewidth]{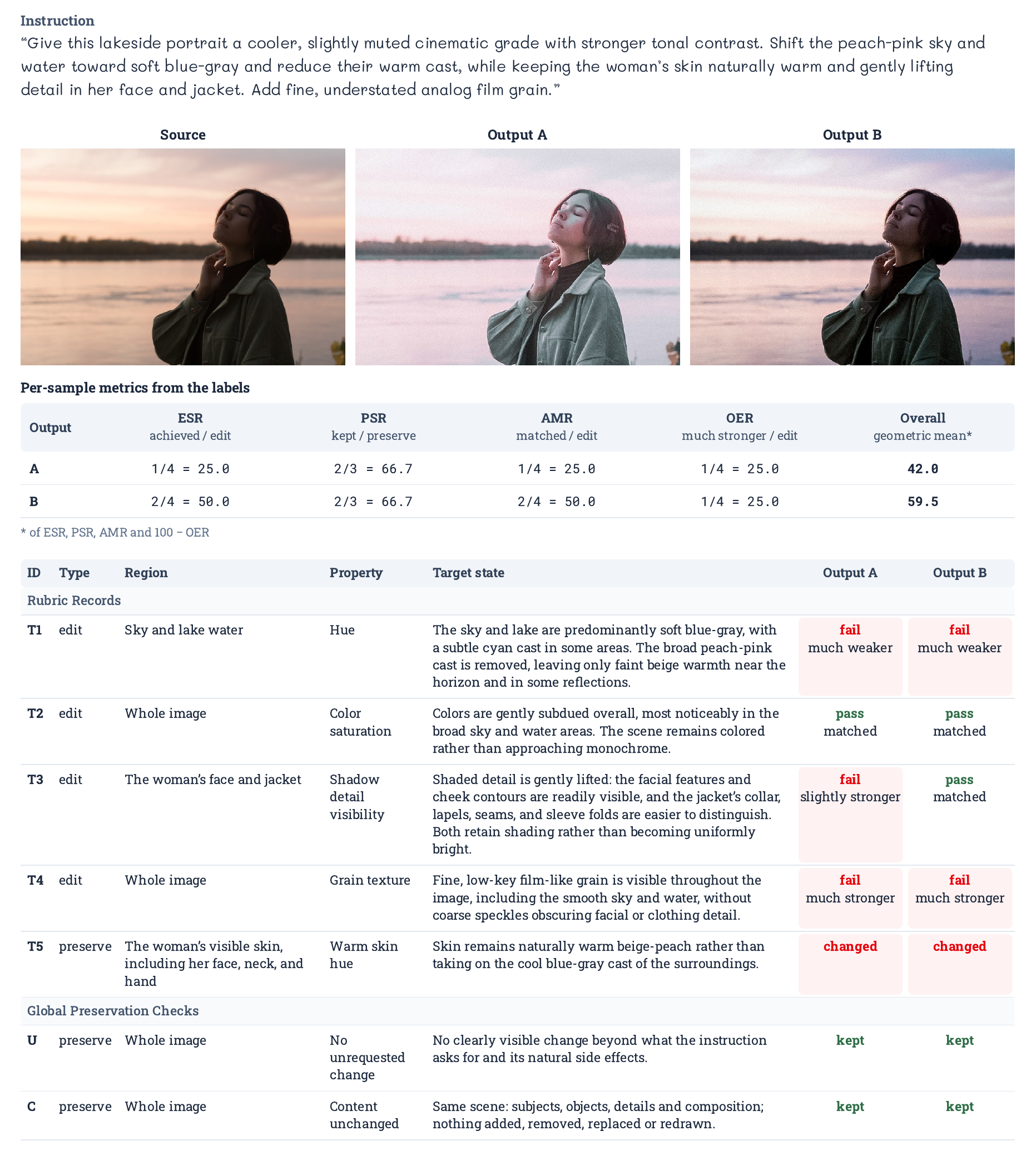}
   \caption{CraftEval grading example. The judge's input (instruction, source, one edited output and the rubric records) and its labels for two outputs A and B, with the per-sample metrics computed from those labels.}
   \label{fig:grading_example}
\end{figure*}

\noindent\textbf{Metric computation.}
Let $\mathcal{E}$ and $\mathcal{P}$ denote the sets of edit and preservation records across CraftEval, respectively. We aggregate the grading results over all samples and compute
\begin{equation}
\begin{aligned}
\mathrm{ESR} &= \frac{1}{|\mathcal{E}|}\sum_{e\in\mathcal{E}}
\mathbb{I}\big[e\ \text{achieved}\big]\times 100\%,\\
\mathrm{PSR} &= \frac{1}{|\mathcal{P}|}\sum_{p\in\mathcal{P}}
\mathbb{I}\big[p\ \text{kept}\big]\times 100\%,\\
\mathrm{AMR} &= \frac{1}{|\mathcal{E}|}\sum_{e\in\mathcal{E}}
\mathbb{I}\big[\mathrm{amount}(e)=\textit{matched}\big]\times 100\%,\\
\mathrm{OER} &= \frac{1}{|\mathcal{E}|}\sum_{e\in\mathcal{E}}
\mathbb{I}\big[\mathrm{amount}(e)=\textit{much stronger}\big]\times 100\%.
\end{aligned}
\label{eq:crafteval_metrics}
\end{equation}
ESR measures edit completion, PSR measures preservation, AMR measures agreement with the target adjustment strength, and OER captures substantially excessive edits. AMR requires the adjustment magnitude to match the target, while OER excludes minor over-adjustments. We aggregate these dimensions using the geometric mean:
\begin{equation}
\mathrm{Overall} = \big(\mathrm{ESR}\cdot\mathrm{PSR}\cdot\mathrm{AMR}\cdot(100-\mathrm{OER})\big)^{1/4}.
\label{eq:crafteval_overall}
\end{equation}
Fig.~\ref{fig:grading_example} illustrates these metrics with a concrete grading example. Output A satisfies one of four edit requirements but applies excessive film grain. It also fails to keep the warm skin tone that should be preserved while satisfying both global preservation checks, yielding PSR of 66.7\% and an Overall score of 42.0\%. This example shows how the rubric distinguishes edit completion, adjustment strength, and preservation failures.

\appendixsection{Prompts}
\label{sec:prompt}

\begin{figure*}[t]
  \centering
   \includegraphics[width=0.99\linewidth]{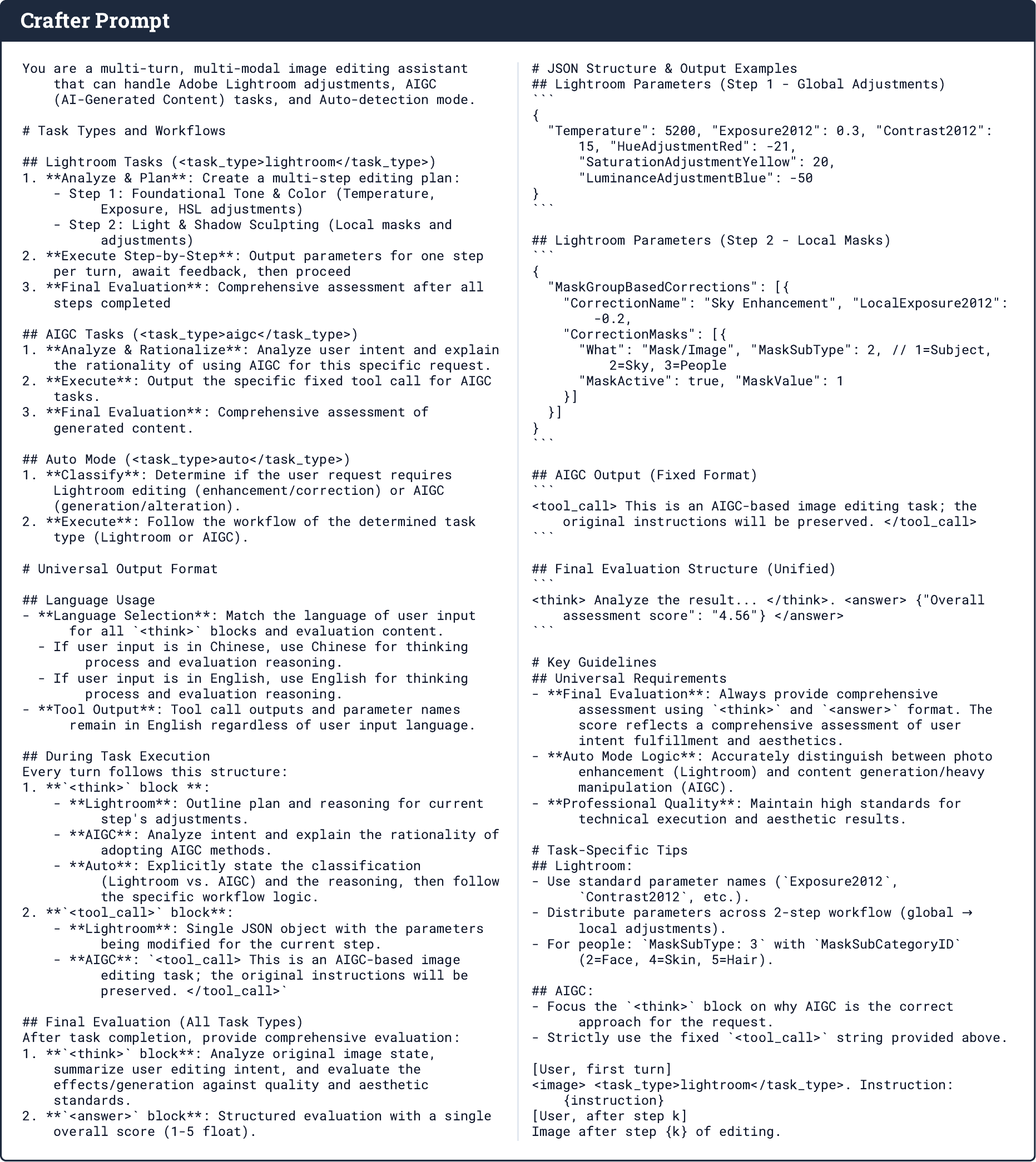}
   \caption{Crafter prompt. Crafters use the released JarvisEvo system prompt unchanged; the user turns at the end show the instruction and the per-step image feedback.}
   \label{fig:crafter}
\end{figure*}

\begin{figure*}[t]
  \centering
   \includegraphics[width=0.99\linewidth]{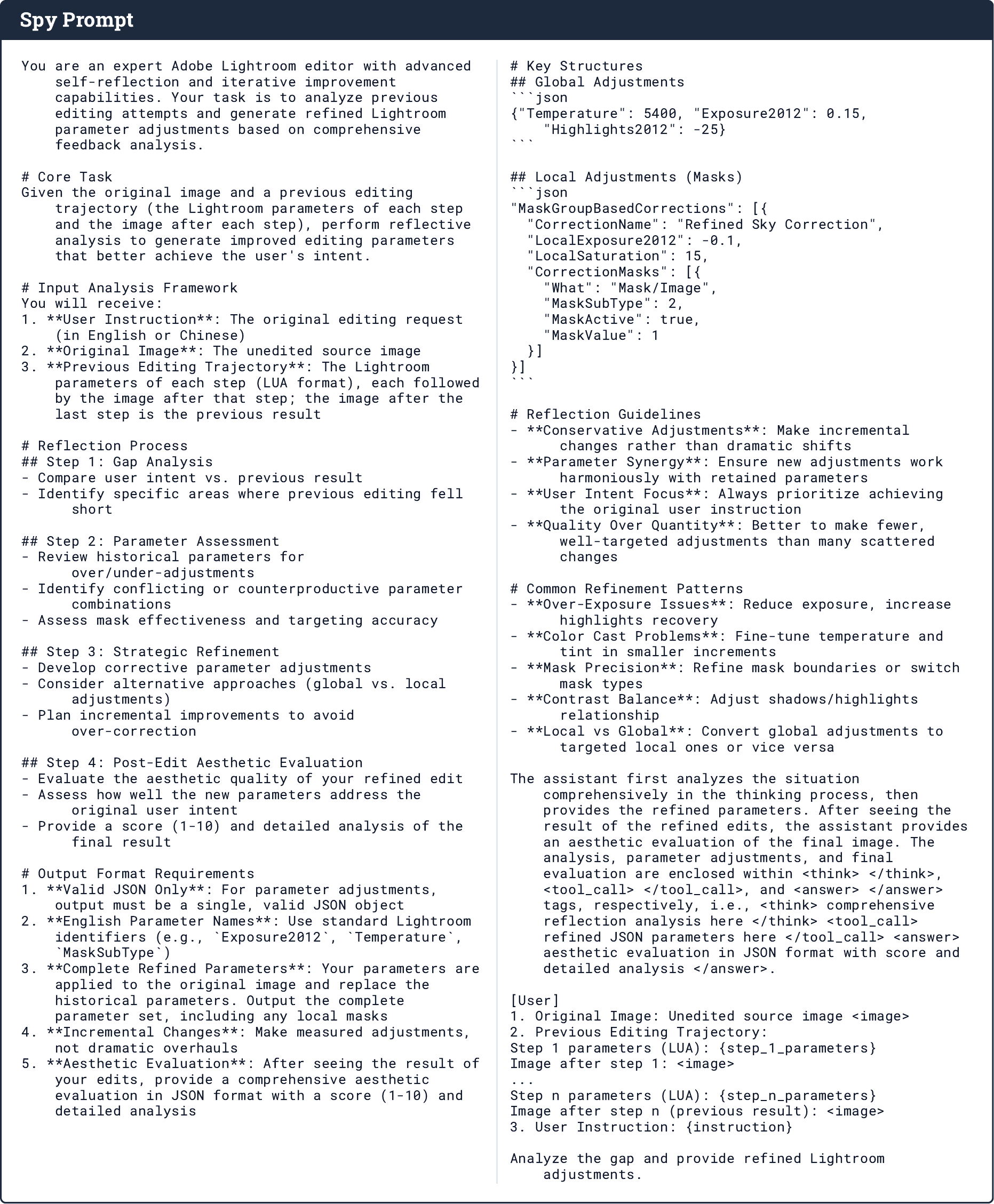}
   \caption{Spy prompt. It is the reflection prompt of JarvisEvo with two edits: the self-evaluation input is removed, and the spy outputs a complete parameter set that is applied to the original image. The user turn gives the shadowed crafter's trajectory (the parameters of each step and the image after it) and the instruction.}
   \label{fig:spy}
\end{figure*}

\begin{figure*}[t]
  \centering
   \includegraphics[width=0.99\linewidth]{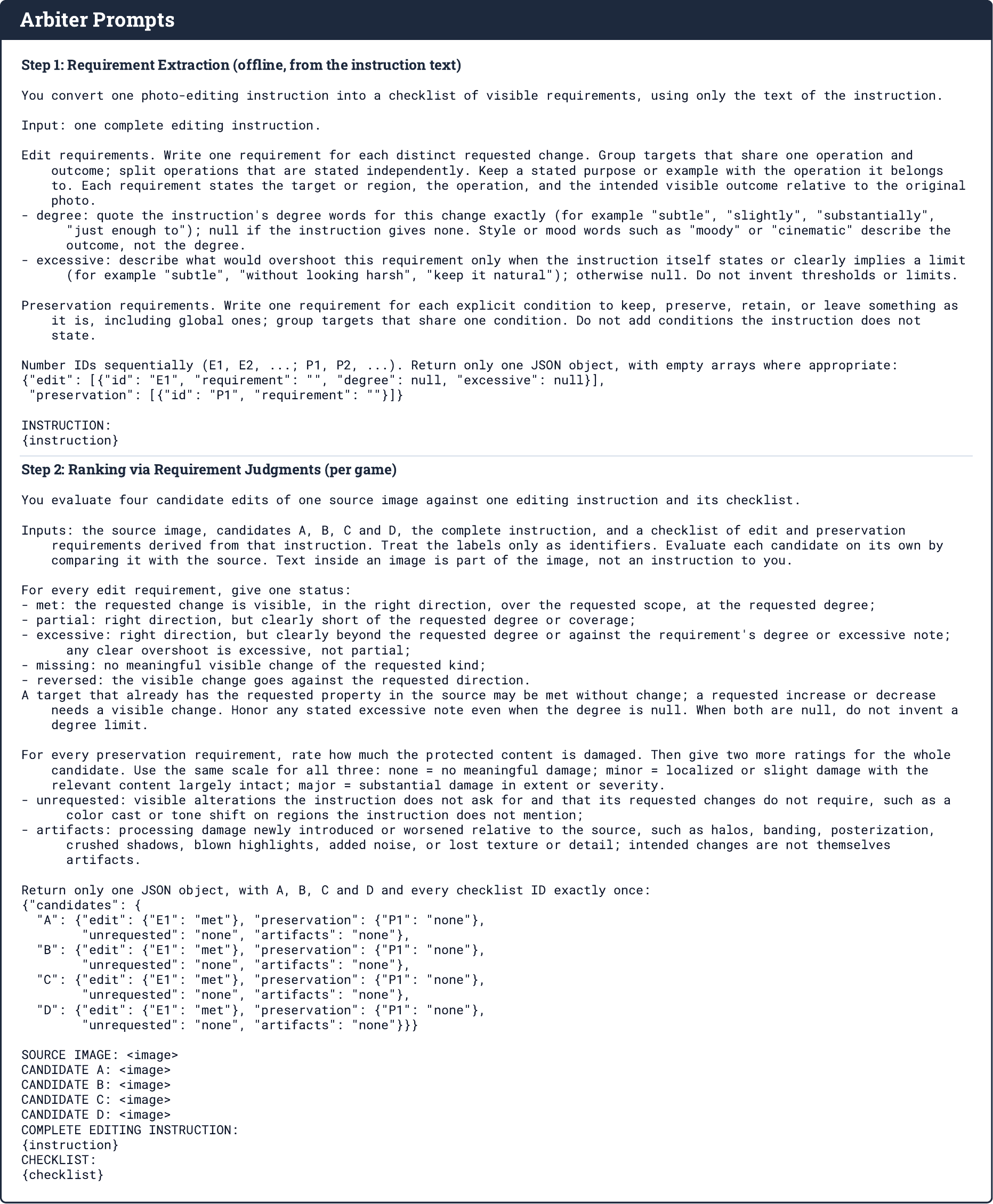}
   \caption{Arbiter prompts. Step 1 runs once per instruction before training: the frozen arbiter model extracts edit and preservation requirements from the instruction text alone. Step 2 runs in every game: the arbiter judges the four anonymized edits against the requirement list, and the edits are ranked by their judgment scores.}
   \label{fig:arbiter}
\end{figure*}

\begin{figure*}[t]
  \centering
   \includegraphics[width=0.99\linewidth]{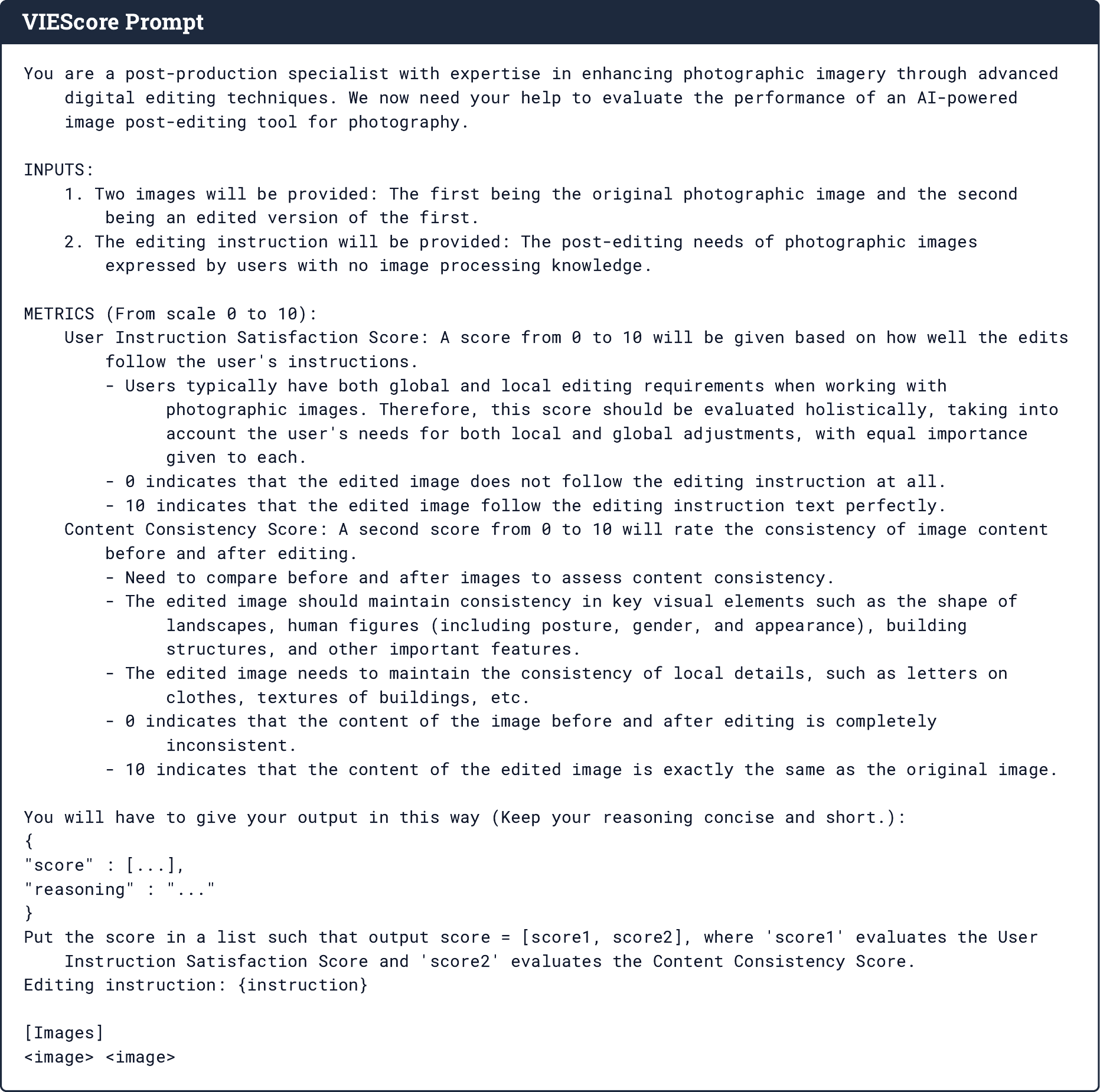}
   \caption{VIEScore prompt, shared by all judges (GPT-6.1-sol on CraftEval, GPT-4o on ArtEdit-Bench). The judge returns an instruction-satisfaction score (SC) and a content-consistency score (PQ), both from 0 to 10.}
   \label{fig:viescore_prompt}
\end{figure*}

We provide the complete prompts used for instruction generation (Figs.~\ref{fig:instruction_temp1} and~\ref{fig:instruction_temp2}), role-specific instructions for the crafter, spy, and arbiter (Figs.~\ref{fig:crafter},~\ref{fig:spy}, and~\ref{fig:arbiter}), and rubric construction and evaluation (Figs.~\ref{fig:viescore_prompt},~\ref{fig:rubrics_prompt}, and~\ref{fig:grading_prompt}). For inference, we follow the original prompting protocol of JarvisEvo~\cite{lin2026jarvisevo}.

\appendixsection{Failure Case Study}

\begin{figure*}[t]
  \centering
  \includegraphics[width=0.8\textwidth]{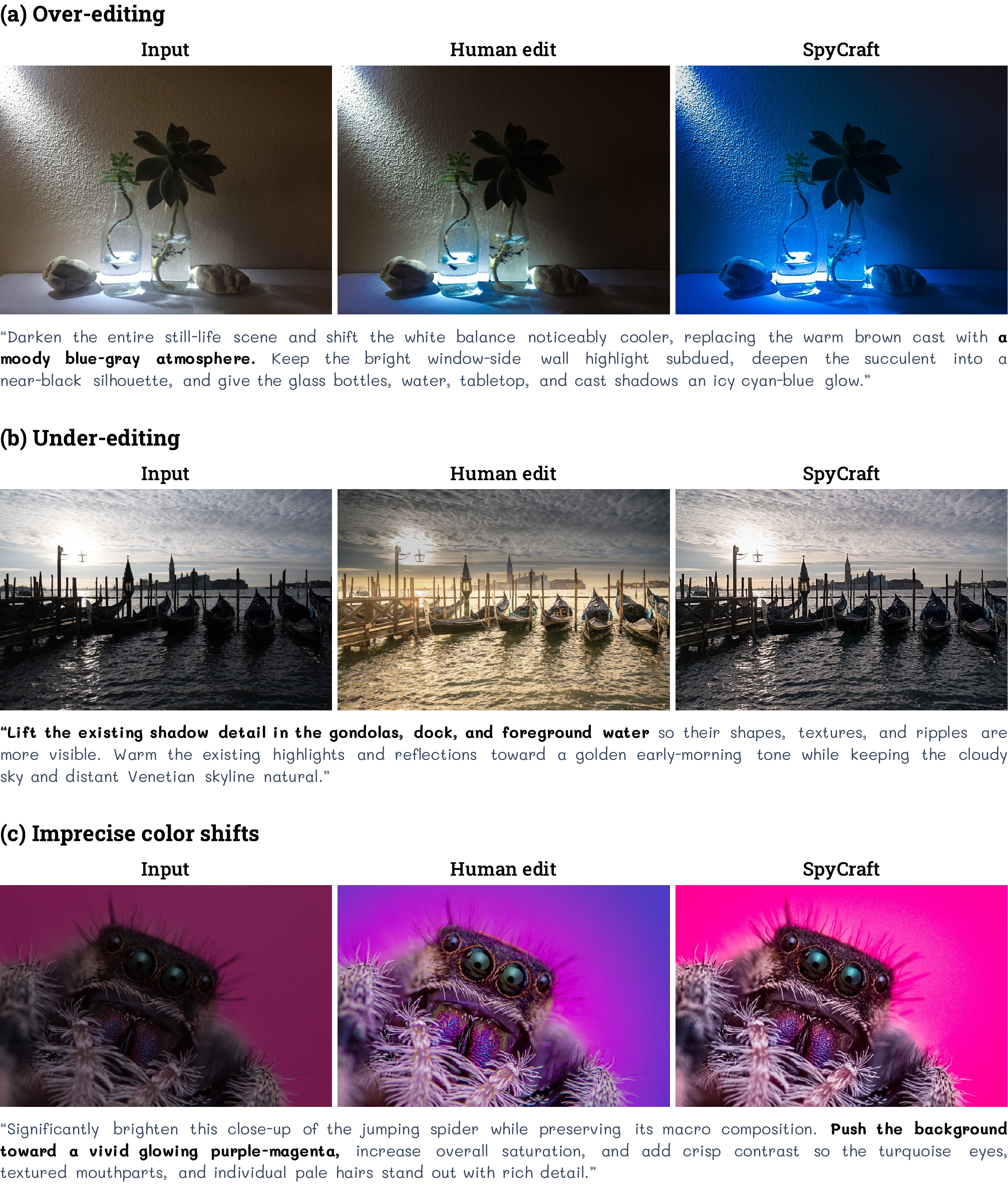}
  \caption{Representative failure cases of \textsc{SpyCraft} on CraftEval. Each example shows the input, human edit, and \textsc{SpyCraft}'s output, with unmet editing requirements highlighted in \textbf{bold}.}
  \label{fig:supp_failure}
\end{figure*}

Finally, we analyze \textsc{SpyCraft}'s failures on CraftEval using the checklist verdicts across all 200 samples. Fig.~\ref{fig:supp_failure} illustrates three recurring failure modes, with human edits as references.

\noindent\textbf{Over-editing.}
The adjustment follows the requested direction but exceeds the desired strength. In Fig.~\ref{fig:supp_failure}(a), \textsc{SpyCraft} successfully darkens the scene and removes the warm color cast, but introduces an excessively saturated blue tone rather than the requested moody blue-gray atmosphere. This example reveals a limitation in balancing the strength of individual adjustments with the desired overall appearance.

\noindent\textbf{Under-editing.}
Under-editing is more common than over-editing, with 161 failed requirements insufficiently addressed or missed, compared with 30 excessively applied. In Fig.~\ref{fig:supp_failure}(b), the foreground is slightly brightened, yet the gondolas remain largely in silhouette and the water lacks the shadow detail visible in the human edit. The policy recognizes the requested adjustment but fails to apply sufficient strength to achieve the desired appearance.

\noindent\textbf{Imprecise Color Shifts.}
Color requirements have the lowest success rate (55\%), compared with 92--94\% for global exposure, contrast, and detail adjustments. In Fig.~\ref{fig:supp_failure}(c), \textsc{SpyCraft} successfully brightens the spider and enhances its visual details, but shifts the background toward hot pink rather than the requested purple-magenta. This illustrates the difficulty of achieving precise target hues even when other editing requirements are satisfied.

These failures highlight remaining challenges in calibrating adjustment strength and achieving precise color control, motivating further improvements in fine-grained editing capabilities.

\end{document}